\documentclass[letterpaper]{article}
\usepackage{iclr2027_conference,times}
\usepackage{amsmath,amssymb,graphicx,booktabs,multirow,tabularx}
\usepackage{placeins,longtable,float,needspace}
\usepackage{enumitem}
\usepackage{hyperref,url}
\usepackage{xcolor}
\hypersetup{hidelinks,pdfauthor={Aryama V Murthy, Yashas Kotre, Mukund Hebbar, Maneesh Kumar Singh, Priyesh Shukla},pdftitle={RelaySpec: Adapting Frozen Speculative Drafters with Linear Maps},pdfsubject={},pdfkeywords={}}
\title{RelaySpec: Adapting Frozen Speculative Drafters with Linear Maps}
\author{Aryama V Murthy$^{1}$\quad Yashas Kotre$^{1}$\quad Mukund Hebbar$^{1}$\\
\bfseries Maneesh Kumar Singh$^{2}$\quad Priyesh Shukla$^{1}$\\[3pt]
\normalfont $^{1}$International Institute of Information Technology, Hyderabad\quad $^{2}$BharatGen Consortium}
\iclrfinalcopy
\makeatletter\let\rowsinput\@@input\makeatother
\newcommand{\hd}[1]{\begin{tabular}[b]{@{}c@{}}#1\end{tabular}}
\makeatletter
\def\LT@makecaption#1#2#3{\LT@mcol\LT@cols c{\hbox to\z@{\hss\parbox[t]\LTcapwidth{\normalsize
  \sbox\@tempboxa{#1{#2: }#3}\ifdim\wd\@tempboxa>\hsize#1{#2: }#3\else\hbox to\hsize{\hfil\box\@tempboxa\hfil}\fi
  \endgraf\vskip\baselineskip}\hss}}}
\makeatother
\begin{document}
\maketitle
\begingroup\renewcommand{\thefootnote}{}\makeatletter\renewcommand{\@makefntext}[1]{\noindent#1}\makeatother
\footnotetext{An earlier version of this work was made publicly available on OpenReview on October 3, 2026, as a submission to ICLR 2027 (\url{https://openreview.net/forum?id=agAQ2i7viU}).}\endgroup
\suppressfloats[t]
\begin{abstract}
Speculative decoding accelerates autoregressive LLM inference by using a lightweight drafter to propose tokens that the target verifies in parallel. Recent high-performance drafters improve proposal quality by conditioning on intermediate features from the target model. This coupling, however, makes the drafter difficult to reuse when the target changes. LoRA adaptation shifts these features, and replacing the target can even change their dimensionality. We introduce RelaySpec, a method that adapts a pretrained drafter to a new target by learning a linear transformation of the new target's features, while keeping the drafter's transformer frozen. When transferring a Qwen3-4B drafter to Qwen3-8B with in-domain fitting data, the adapted drafter reaches 94--100\% of native-drafter throughput across math, code, and chat. The reverse transfer, from Qwen3-8B to Qwen3-4B, reaches 88--97\%. A single fit on mixed data reaches 99.4\% of native throughput on Spec-Bench, and across model families, the Qwen3-4B drafter adapted to Llama3.1-8B is 1.83$\times$ faster than autoregressive decoding. On five LoRA-fine-tuned targets, RelaySpec speeds up the unadapted DFlash drafter by 1.40$\times$ on average, and by up to 2.42$\times$ on two further targets. In vLLM serving, one frozen drafter serves Qwen3-4B, a LoRA fine-tune of it and Qwen3-8B together, with 2.91--3.83$\times$ the throughput of autoregressive decoding. RelaySpec also generalizes to EAGLE-3, improving throughput by up to 105\% over the unadapted drafter across three LoRA-fine-tuned targets. RelaySpec adapts an existing drafter with thousands of target-generated trajectories instead of training a new one from scratch, which for DFlash takes roughly 800,000 examples.

\end{abstract}
\section{Introduction}\label{sec:introduction}
\begin{figure}[t]
\centering
\includegraphics[width=\textwidth]{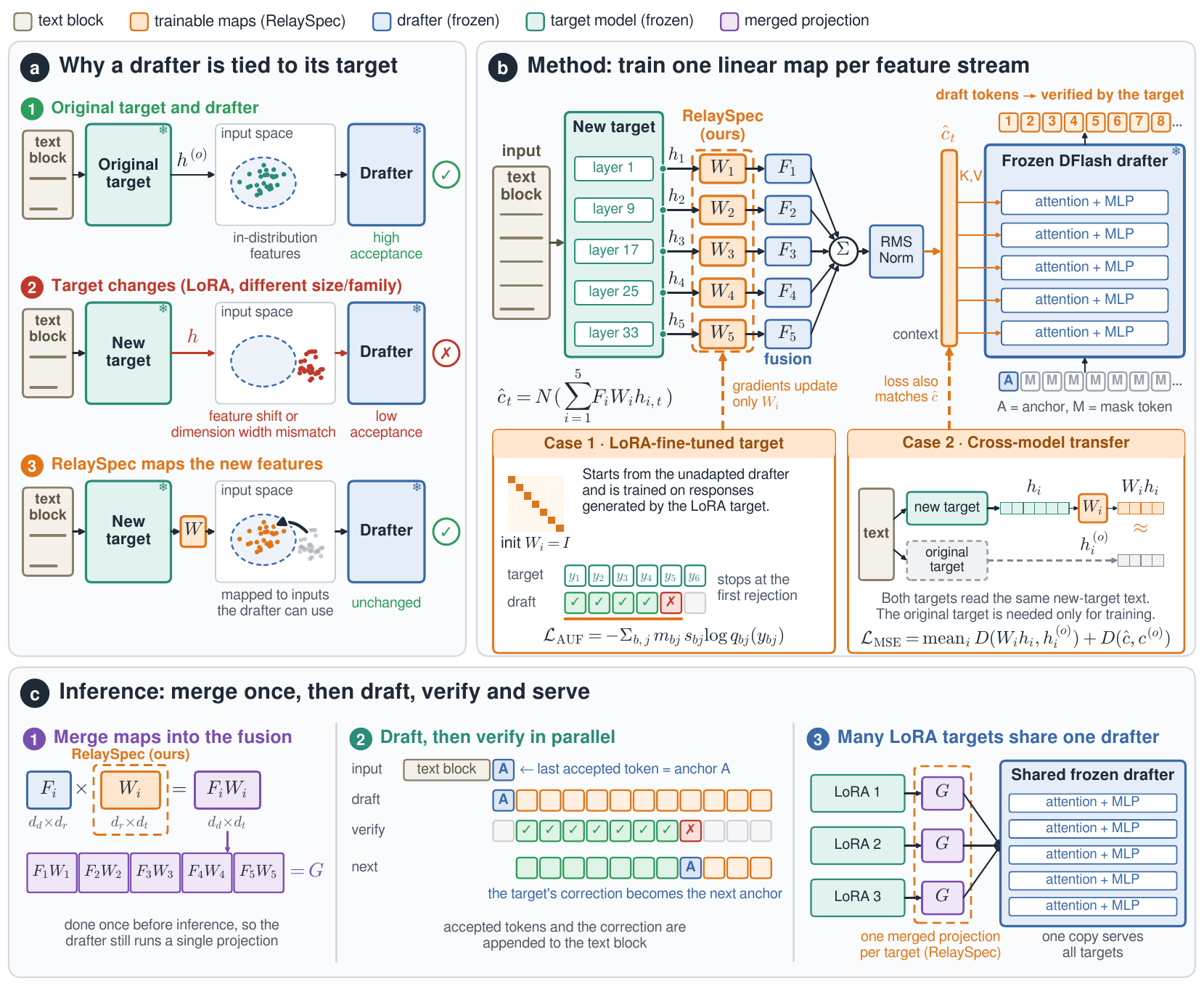}
\caption{RelaySpec overview. (a) A feature-conditioned drafter trained for one target degrades when the target is fine-tuned and fails when it is replaced. (b) RelaySpec trains only the linear maps $W_i$ in front of the frozen fusion blocks $F_i$ and merges them into the fusion projection for inference. For the Qwen3-8B target with the Qwen3-4B drafter, the new-target, original-target and drafter widths are $d_t=4096$ and $d_r=d_d=2560$. Details: Appendices~\ref{app:models} and~\ref{app:audit-recipes}.}
\label{fig:relayspec-overview}
\end{figure}

The latency and cost of generating outputs matter more as large language models become more capable and are deployed across more tasks. Autoregressive decoding generates one token at a time from a transformer decoder. This serial computation creates a performance bottleneck and can leave modern GPUs underutilized~\citep{cai2024medusa}.

Speculative decoding accelerates a language model, called the \emph{target}, using a smaller model or prediction module, called the \emph{drafter}. The drafter proposes several candidate tokens, and the target checks them in parallel. Verification keeps an accepted prefix and replaces the first rejected proposal with a correction token. Appropriate acceptance and correction rules preserve the target's output distribution~\citep{leviathan2023speculative,chen2023sampling}. Speedup depends primarily on the length of the accepted prefix in each proposed block, together with the time spent drafting and verifying that block. See~\citet{xia2024survey} for a broader survey.

Recent high-performance drafters condition on the target's own hidden states. EAGLE drafts autoregressively in feature space, starting from the target's hidden states just before the language-model head~\citep{li2024eagle}, whereas EAGLE-3 fuses low-, middle- and high-level features taken from three target layers~\citep{li2025eagle3}. DFlash reads hidden states from five fixed target layers, combines them through a fusion projection and RMSNorm, and supplies the fused context as keys and values to every drafter layer, predicting a whole block of tokens in one block-diffusion pass~\citep{chen2026dflash}. In both families, the drafter's input interface is trained against one target's features.

This dependence degrades the drafter when a LoRA adapter~\citep{hu2022lora} is added to the target model and can make it incompatible when the target model itself changes. The hidden states change, sometimes in width, and so do the continuations the drafter must predict. Retraining target-specific drafters from scratch increases training and maintenance costs. Can we instead reuse an existing drafter by adapting only its target-feature inputs for cases where no native drafter for the new target exists?

We introduce RelaySpec, which learns a linear transformation of the target's features while the target and drafter stay frozen (Figure~\ref{fig:relayspec-overview}). We learn it as one linear map per feature stream and multiply each map into the drafter's fusion projection before inference, so the drafter still runs a single projection. For a target of the same width, this is equivalent to a direct update of the fusion projection (Section~\ref{sec:method-inputs}).

\begin{figure}[t]
\centering
\begin{minipage}{.485\linewidth}\centering\includegraphics[width=\linewidth]{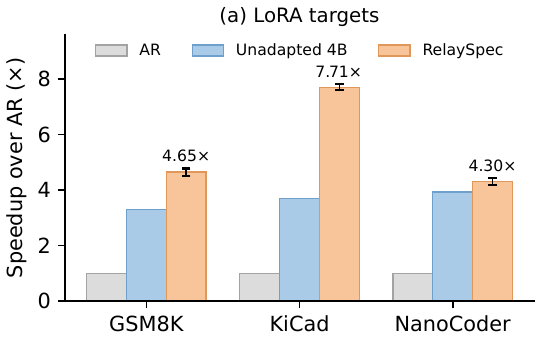}\end{minipage}\hfill
\begin{minipage}{.485\linewidth}\centering\includegraphics[width=\linewidth]{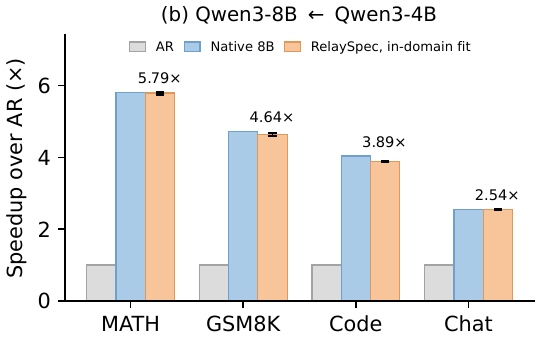}\end{minipage}
\caption{Single-request speedups on 128 prompts per workload. RelaySpec bars average three fits (error bars show the std. dev). Details: Tables~\ref{tab:main} and~\ref{tab:same-domain} and Appendix~\ref{app:expansion}.}
\label{fig:headline}
\end{figure}

RelaySpec uses training signals that match the change in the feature interface. For a LoRA-fine-tuned target, identity-initialized maps preserve the existing interface and receive token supervision. For cross-model transfer, the maps are trained to reconstruct the original target's features and fused context. Figure~\ref{fig:headline} shows the resulting throughput. Our contributions are as follows.
\begin{itemize}
\item \textbf{Input-only adaptation.} We adapt a feature-conditioned drafter by training only a linear transformation of the target's features. We use per-stream linear maps, which merge into its fusion projection and, for targets of the same width, are equivalent to a direct update of it.
\item \textbf{LoRA and cross-model transfer.} RelaySpec speeds up LoRA-fine-tuned targets by up to 2.42$\times$ over the unadapted drafter, on par with or ahead of SD$^2$~\citep{berdoz2026steering}, and reaches 94--100\% of native throughput on Qwen3-8B with in-domain fitting data from a few thousand trajectories.
\item \textbf{Generalization.} The maps work with DFlash and EAGLE-3 drafters and on two GPU architectures.
\end{itemize}

\section{Related work}\label{sec:related-work}
RelaySpec builds upon feature-conditioned drafters like DFlash~\citep{chen2026dflash} and EAGLE-3~\citep{li2025eagle3}. When the target model changes, the usual remedy is to retrain or distill the drafter~\citep{zhou2024distillspec}, or to update it online from serving traffic~\citep{liu2024online}. Domain-specific drafter training can also raise acceptance on its own~\citep{hong2025domaindraft}. SD$^2$~\citep{berdoz2026steering} and OmniDraft~\citep{ramakrishnan2025omnidraft} adapt a pretrained drafter, but they still update its weights. PARD~\citep{an2026pard} and the target-independent mode of PARD-2~\citep{an2026pard2} avoid per-target training with drafters that read no target features, whereas Osprey~\citep{bie2026osprey} pretrains a target-agnostic drafter and still adapts it to each target. Text-level bridges such as universal assisted generation~\citep{hf2024uag}, TokenTiming~\citep{xiao2025tokentiming} and the algorithms of~\citet{timor2025heterogeneous} allow drafting across different vocabularies. RelaySpec instead keeps the drafter frozen and trains only its input maps (Table~\ref{tab:related}).

These maps build on evidence that a single linear layer can connect independently trained networks~\citep{bansal2021stitching}. Linear maps can also transfer features between language models~\citep{chen2025stitching} and align their concept representations~\citep{huang2025cross}. RepSpec adds linear structure while training a new drafter and merges it for inference~\citep{huo2026repspec}, whereas RelaySpec merges its maps into an existing frozen drafter. Because this drafter stays shared, RelaySpec also fits multi-LoRA serving systems such as S-LoRA~\citep{sheng2024slora} and Punica~\citep{chen2024punica}. These systems serve LoRA variants of one base model. RelaySpec goes further, since the same frozen drafter with linear maps also serves models of different sizes (Section~\ref{sec:serving}) and transfers across model families (Section~\ref{sec:main-results}).

\begin{table}[H]\centering\footnotesize
\caption{Methods that adapt a drafter to a new target. The ``Shown to support'' columns report what each paper demonstrates.}
\label{tab:related}
\setlength{\tabcolsep}{3pt}
\begin{tabularx}{\linewidth}{@{}>{\raggedright\arraybackslash}p{2.3cm}>{\raggedright\arraybackslash}X>{\centering\arraybackslash}p{2.0cm}>{\centering\arraybackslash}p{2.0cm}>{\centering\arraybackslash}p{2.0cm}@{}}\toprule
Method & Trained for a new target & Drafter frozen & Shown to support a different-size target & Shown to support a different-family target\\\midrule
SD$^2$\newline\citep{berdoz2026steering} & Steering projections + whole drafter & No (a) & Yes (b) & No\\
PARD-2\newline\citep{an2026pard2} & Drafter + feature projection, none in target-independent mode (c) & No (c) & Yes (c) & No\\
Osprey\newline\citep{bie2026osprey} & Feature projection, vocabulary, whole drafter & No & Yes & Yes\\
OmniDraft\newline\citep{ramakrishnan2025omnidraft} & Whole drafter or LoRA adapters, online & No & Yes (e) & Yes (e)\\
\textbf{RelaySpec} & \textbf{Linear input maps only} & \textbf{Yes} & \textbf{Yes} & \textbf{Yes (d)}\\\bottomrule
\end{tabularx}
\par\raggedright\scriptsize
(a) The main method fine-tunes the drafter, and a frozen variant is a weaker ablation. We evaluate both (Section~\ref{sec:sd2}).
(b) SD$^2$ does not adapt a drafter's existing feature input, so a target with a different input width is incompatible.
(c) PARD-2 has two modes. The target-dependent mode trains a drafter with a feature projection for each target, and the target-independent mode trains nothing per target, reads no target features and serves Qwen3-8B/14B/32B unchanged (the ``Yes'').
(d) Via a text-level token bridge.
(e) OmniDraft bridges models through their vocabularies with a standalone drafter, so it does not supply the hidden states that a feature-conditioned drafter such as DFlash reads.
\end{table}

\section{Method}\label{sec:method}
RelaySpec adapts an existing drafter to a new target by training only linear maps on the target features the drafter receives, and the target and drafter weights stay frozen. We call the model that the drafter was originally trained for the \emph{original target}, and the model we want to accelerate the \emph{new target}. Results use one of two references. When the new target is the original target with a LoRA adapter, the reference is the \emph{unadapted drafter}, the original drafter used as is. When the new target is a different model, the reference is that model's \emph{native drafter}, which was originally trained for it.

\subsection{DFlash and the feature maps}\label{sec:method-inputs}
DFlash begins each block with the last token already committed by the target, called the \emph{anchor}~\citep{chen2026dflash}. The drafter receives this known token followed by 15 masked positions, DFlash's default, and predicts the next 15 tokens in one pass. The anchor itself is not a proposal. The target checks the proposals in parallel.

DFlash also reads hidden states from five fixed target layers. Its original fusion projection combines those states, applies RMSNorm, and supplies the context as keys and values to every drafter layer~\citep{chen2026dflash}. The anchor and masked positions provide queries, and only target states before the anchor are visible. Let $K$ be the number of target layers the drafter reads ($K=5$ for DFlash), and we call the output of each such layer a feature stream. At token position $t$, $h^{(o)}_{i,t}\in\mathbb R^{d_r}$ and $h_{i,t}\in\mathbb R^{d_t}$ are the hidden-state vectors of stream $i$ in the original and new targets, whose hidden widths are $d_r$ and $d_t$. The frozen fusion block $F_i\in\mathbb R^{d_d\times d_r}$, the columns of the fusion projection that read stream $i$, projects to drafter width $d_d$. A bias-free map $W_i\in\mathbb R^{d_r\times d_t}$ gives
\begin{equation}
\begin{gathered}
 c^{(o)}_t=N\!\left(\sum_{i=1}^{K}F_i h^{(o)}_{i,t}\right),\\[1pt]
 \widehat c_t=N\!\left(\sum_{i=1}^{K}F_iW_i h_{i,t}\right),
\end{gathered}
\label{eq:context}
\end{equation}
where $N$ is the frozen RMSNorm, $c^{(o)}_t$ is the original context vector, and $\widehat c_t$ is the context vector with our linear maps applied. The same $W_i$ is applied at every token position. Only the $W_i$ are trained, and everything else stays frozen.

Before inference, we multiply each map into its fusion block and concatenate the products to obtain
\begin{equation}
\begin{gathered}
 G=[F_1W_1\;\cdots\;F_KW_K]\in\mathbb R^{d_d\times Kd_t},\\[1pt]
 \widehat c_t=N(G[h_{1,t};\ldots;h_{K,t}]).
\end{gathered}
\label{eq:merge}
\end{equation}
Thus one projection computes the mapped context, exactly as in the original drafter (Figure~\ref{fig:relayspec-overview}, with alternatives compared in Section~\ref{sec:ablations}). When the new target's width differs, the merged projection simply reads the new width, at the cost of a slightly wider projection.

\textbf{An equivalent parameterization.} For a target of the same width, such as a LoRA target, training the maps is equivalent to directly updating the fusion blocks, because these blocks are invertible (Appendix~\ref{app:equivalence}). Tuned separately, the two give similar results (Section~\ref{sec:ablations}).
\subsection{Training the maps}\label{sec:training}
\textbf{LoRA-fine-tuned targets.}
A target LoRA leaves feature width unchanged. Each square map starts at $W_i=I$, preserving the unadapted drafter's initial computation with that target. Mapping the LoRA target's features back onto the base model's would steer the drafter toward the base model's continuations, so we use token supervision instead. We save responses generated by the LoRA target and sample anchors within them (Appendix~\ref{app:audit-scaling}). The following saved tokens provide up to 15 proposal labels, and the anchor receives no loss. Verification stops at the first wrong proposal and later positions can never be accepted, so we supervise the correct prefix and the first wrong proposal, following the accept-until-fail (AUF) loss~\citep{yang2026specauf}.

For block $b$ and proposal position $j$, let $q_{bj}$ be the drafter's token distribution and $y_{bj}$ the saved target token at that position, which serves as its label. An anchor near the end of a response has fewer than 15 following tokens, so $m_{bj}\in\{0,1\}$ marks whether the label exists. The variable $u_{bj}$ is 1 if the prediction is correct or the label is missing, and $s_{bj}$ keeps a position only if every earlier prediction in the block was correct.
\begin{equation}
\begin{aligned}
 u_{bj}&=\mathbf1[\arg\max_v q_{bj}(v)=y_{bj}\ \text{or}\ m_{bj}=0],\quad
 s_{bj}=\operatorname{stopgrad}\!\left(\prod_{k<j}u_{bk}\right),\\
 \mathcal L_{\rm AUF}&=-\frac{\sum_{b,j}m_{bj}s_{bj}\log q_{bj}(y_{bj})}{\sum_{b,j}m_{bj}s_{bj}}.
\end{aligned}\label{eq:auf}
\end{equation}
Gradients pass through the frozen drafter to the maps.

\textbf{Cross-model transfer.}
When the new target is a different model, its hidden states can differ in width and content. We initialize the maps with independent Xavier-uniform values~\citep{glorot2010initialization}. We generate responses with the new target, then run both targets on the saved text to collect paired features. Because both models read the same new-target text, the original target's features describe it in the form the drafter was trained to use. The original target supplies these references during fitting but is absent during adapted inference. For targets with a different tokenizer, paired features are aligned at shared text prefixes (Appendix~\ref{app:audit-recipes}), and proposals pass through a standard text-level bridge~\citep{hf2024uag,timor2025heterogeneous} at each block boundary.

Let $B$ be the number of examples in a batch and $S_b$ a randomly chosen 25\% of the prompt and response token positions in example $b$. Hidden-state norms vary widely across positions, so we compare features with the normalized squared error $D$. The loss matches both individual features and the fused normalized context.
\begin{equation}
 D(u,v)=\frac{\|u-v\|_2^2}{\|v\|_2^2+10^{-6}},
\label{eq:norm-error}
\end{equation}
\begin{equation}
 \mathcal L_{\rm MSE}=\frac1B\sum_{b=1}^{B}\frac1{|S_b|}\sum_{t\in S_b}
 \left[\frac1K\sum_{i=1}^{K}D(W_i h_{i,bt},h^{(o)}_{i,bt})+D(\widehat c_{bt},c^{(o)}_{bt})\right].
\label{eq:mse}
\end{equation}
The two terms have equal weight, padding is excluded, and both targets and the drafter stay frozen. Unlike AUF, reconstruction requires no backward pass through the drafter transformer. We optimize the full objective iteratively. Section~\ref{sec:domain} shows that a closed-form solution of its feature term alone performs nearly as well and compares token supervision and reconstruction on both LoRA-fine-tuned targets and cross-model transfer. Appendix~\ref{app:identity-init} compares Xavier initialization with a rectangular-identity initialization.

\subsection{Extension to EAGLE-3}\label{sec:method-eagle}
EAGLE-3 reads three target feature streams and drafts autoregressively~\citep{li2025eagle3}. We use three maps before its existing feature projection, retain its drafter, and merge the maps as in Equation~\ref{eq:merge}. For LoRA targets, the same AUF loss (Equation~\ref{eq:auf}) covers up to eight token positions. Cross-model transfer uses the reconstruction loss of Equation~\ref{eq:mse}.

\section{Experiments}\label{sec:experiments}
\subsection{Experimental setup}\label{sec:setup}
\textbf{Models.}
We use the released DFlash drafters for Qwen3-4B, Qwen3-8B and Llama3.1-8B~\citep{chen2026dflash,yang2025qwen3,grattafiori2024llama3}. For cross-model transfer, we write new target $\leftarrow$ original target. For example, Qwen3-8B $\leftarrow$ Qwen3-4B is the Qwen3-4B drafter adapted to Qwen3-8B. Appendix~\ref{app:protocol} gives model revisions, feature layers and widths.

\textbf{Training.}
For LoRA targets, we train the maps for one epoch on 4,096 rollouts generated by the target, with AUF loss (Equation~\ref{eq:auf}) using up to 32 anchors per rollout. For cross-model transfer, we train them for three epochs on 16,384 trajectories that the new target generates, with the reconstruction loss (Equation~\ref{eq:mse}). We chose 32 AUF anchors per rollout and 25\% of positions for reconstruction by trading throughput against fitting time. Using 128 anchors adds 4.3--6.7\% throughput but fits 2.5--3.5$\times$ slower (Appendix~\ref{app:audit-scaling}), and supervising 50\% or 100\% of positions changes throughput by $-3.7$ to $+2.2$\% (Appendix~\ref{app:scaling}). We train on same-domain, same-dataset; same-domain, different-dataset; and cross-domain data (to measure how far one fit carries beyond its domain); see Tables~\ref{tab:same-domain} and~\ref{tab:cross-domain}. Every main configuration is fit on three training subsets (different data-selection seeds, same optimization seed). Appendices~\ref{app:training} and~\ref{app:audit-recipes} give the exact recipes and data splits.

\textbf{Evaluation.}
Unless stated otherwise, we use a \emph{single-request setting}, with BF16 Transformers inference~\citep{wolf2020transformers} on one L40S GPU and 128 held-out prompts per workload with a 2,048-token output cap. We test greedy decoding (temperature 0) and temperature-1 sampling (top-$p$ 1). We evaluate each fit with 3 GPU timing passes and report the overall mean (Appendix~\ref{app:expansion}).

\textbf{Metrics.}
Throughput is averaged over requests. The acceptance length $\tau$ is the average number of tokens emitted per verification step, including the token contributed by the target. Serving throughput is all returned tokens divided by wall time, HM is the harmonic mean over workloads, and $\times$native is throughput relative to the native drafter. Appendix~\ref{app:timing} gives the timing details.

\subsection{Main results}\label{sec:main-results}
\begin{table}[t]
\centering
\caption{LoRA-fine-tuned targets, single-request setting. Speedup is relative to autoregressive decoding (AR), and the row below RelaySpec is relative to the unadapted DFlash drafter (std. dev at most 0.06). Details: Appendix~\ref{app:expansion-repeats}.}
\label{tab:main}
\footnotesize
\setlength{\tabcolsep}{2.1pt}
\begin{tabular}{@{}l*{12}{r}@{}}
\toprule
& \multicolumn{6}{c}{Qwen3-4B + LoRA} & \multicolumn{4}{c}{Qwen3-8B + LoRA} & & \\
\cmidrule(lr){2-7}\cmidrule(lr){8-11}
Method & \multicolumn{2}{c}{GSM8K} & \multicolumn{2}{c}{KiCad} & \multicolumn{2}{c}{NanoCoder} & \multicolumn{2}{c}{GSM8K} & \multicolumn{2}{c}{CodeAlpaca} & \multicolumn{2}{c}{\emph{Avg.}} \\
\midrule
\rowsinput generated/lora_rows.tex 
\end{tabular}
\setlength{\tabcolsep}{6pt}
\end{table}

\begin{table}[t]
\centering
\caption{Cross-model transfer with in-domain fitting data, single-request setting (std. dev of $\times$native at most 0.05). Details: Appendix~\ref{app:expansion-domain}.}
\label{tab:same-domain}
\footnotesize
\setlength{\tabcolsep}{3pt}
\begin{tabular}{@{}l*{10}{r}@{}}
\toprule
& \multicolumn{4}{c}{Same dataset} & \multicolumn{6}{c}{Other dataset} \\
\cmidrule(lr){2-5}\cmidrule(lr){6-11}
Fitting data & \multicolumn{2}{c}{Chat} & \multicolumn{2}{c}{CodeAlpaca} & \multicolumn{4}{c}{NuminaMath} & \multicolumn{2}{c}{CodeAlpaca} \\
\cmidrule(lr){2-3}\cmidrule(lr){4-5}\cmidrule(lr){6-9}\cmidrule(lr){10-11}
Evaluation & \multicolumn{2}{c}{Chat} & \multicolumn{2}{c}{CodeAlpaca} & \multicolumn{2}{c}{MATH} & \multicolumn{2}{c}{GSM8K} & \multicolumn{2}{c}{LiveCodeBench} \\
\midrule
\rowsinput generated/samedomain_rows.tex 
\end{tabular}
\setlength{\tabcolsep}{6pt}
\end{table}

\begin{table}[!t]
\begin{minipage}[t]{.715\linewidth}\centering
\caption{Cross-model transfer with cross-domain fitting data (std. dev of $\times$native at most 0.04). Details: Appendices~\ref{app:expansion-repeats} and~\ref{app:expansion-domain}.}
\label{tab:cross-domain}
\footnotesize
\setlength{\tabcolsep}{2.6pt}
\begin{tabular}{@{}l*{6}{r}@{}}
\toprule
Fitting data & \multicolumn{6}{c}{NuminaMath} \\
\cmidrule(lr){2-7}
Evaluation & \multicolumn{2}{c}{LiveCodeBench} & \multicolumn{2}{c}{Chat} & \multicolumn{2}{c}{CodeAlpaca} \\
\midrule
\rowsinput generated/crossdomain_rows.tex 
\end{tabular}
\end{minipage}\hfill
\begin{minipage}[t]{.265\linewidth}\raggedright
\caption{\raggedright Overall Spec-Bench speedup over AR for Qwen3-8B $\leftarrow$ Qwen3-4B. Details: Appendix~\ref{app:models}. Other pairs: Appendix~\ref{app:mixed-fits}.}
\label{tab:specbench}
\centering\footnotesize
\setlength{\tabcolsep}{3pt}
\begin{tabular}{@{}lr@{}}
\toprule
Method & Speedup \\
\midrule
\rowsinput generated/specbench_rows.tex 
\end{tabular}
\setlength{\tabcolsep}{6pt}

\end{minipage}
\setlength{\tabcolsep}{6pt}
\end{table}

RelaySpec speeds up the released drafter on all five LoRA-fine-tuned targets (Table~\ref{tab:main}), from 1.05$\times$ on Qwen3-8B + CodeAlpaca~\citep{chaudhary2023codealpaca} to 2.09$\times$ on Qwen3-4B + KiCad~\citep{abijahkaj2026kicad}, and increases $\tau$ almost everywhere. On two further Qwen3-4B targets chosen by a fixed rule, NACHA bank payment files and medical doctor answers, it reaches 2.42$\times$ and 1.36$\times$ over the unadapted drafter, or 10.6$\times$ and 3.3$\times$ over AR (Appendix~\ref{app:new-targets}). The gains hold under temperature-1 sampling (1.04--1.72$\times$), even though AUF trains on greedy targets. They are smallest on code, likely because the released drafter was already trained on CodeAlpaca~\citep{chen2026dflash}. In cross-model transfer, maps fitted on NuminaMath~\citep{li2024numinamath} bring both Qwen drafters close to native speed on MATH~\citep{hendrycks2021math} and GSM8K~\citep{cobbe2021gsm8k} (Table~\ref{tab:same-domain}, and Appendix~\ref{app:fresh} for new MATH prompts), but fall behind on code (LiveCodeBench~\citep{jain2024livecodebench}) and chat (UltraFeedback~\citep{cui2024ultrafeedback}, Table~\ref{tab:cross-domain}), which Section~\ref{sec:crossdomain} traces to the fitting data. A transferred Llama3.1-8B drafter also gives Llama3.2-3B~\citep{meta2024llama32}, which has no DFlash drafter, a 1.61--2.35$\times$ speedup over autoregressive decoding (Appendix~\ref{app:llama-table}). On Spec-Bench~\citep{xia2024survey}, whose 480 prompts span six task types, one set of maps fitted on mixed math, code, and chat data reaches 99.4\% of native throughput (Table~\ref{tab:specbench}).

\subsection{How far does a fit carry across domains?}\label{sec:crossdomain}
Maps fitted only on math data keep most of the throughput of in-domain fits on code and chat (Tables~\ref{tab:same-domain} and~\ref{tab:cross-domain}). For Qwen3-8B $\leftarrow$ Qwen3-4B they reach 83.9\% and 89.7\% of native throughput on LiveCodeBench and Chat. Because the maps never see code or chat, this suggests that they learn a largely domain-general correspondence between the two models' hidden-state spaces, which in-domain data then refines. Across model families the retention is lower (67--79\% of the in-domain fits and 51--65\% of native throughput). The tokenizer bridge takes only 2.0--4.1\% of request time (Appendix~\ref{app:e4}), so most of this gap comes from lower acceptance.

\subsection{How much target-specific supervision is needed?}\label{sec:scaling}
\begin{figure}[!ht]
\centering
\includegraphics[width=\linewidth]{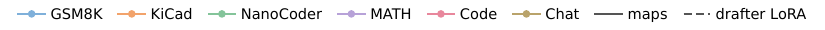}\\
\begin{minipage}{.331\linewidth}\centering\includegraphics[width=\linewidth]{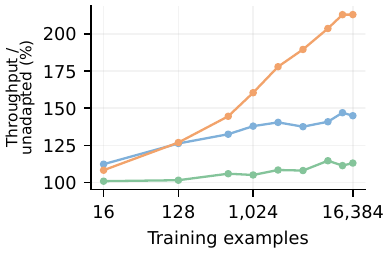}\end{minipage}\hfill
\begin{minipage}{.331\linewidth}\centering\includegraphics[width=\linewidth]{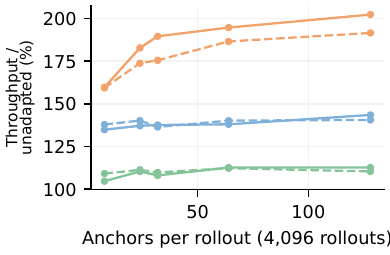}\end{minipage}\hfill
\begin{minipage}{.331\linewidth}\centering\includegraphics[width=\linewidth]{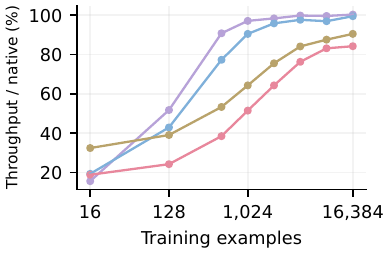}\end{minipage}
\caption{Supervision scaling (single-request). The left and middle panels vary training examples and anchors for the LoRA-fine-tuned Qwen3-4B targets. Dashed lines train LoRA on the drafter instead of maps. The right panel shows cross-model transfer Qwen3-8B $\leftarrow$ Qwen3-4B with NuminaMath fits and 25\% of positions supervised. Details: Appendices~\ref{app:scaling} and~\ref{app:audit-scaling}.}
\label{fig:scaling-main}
\end{figure}

Figure~\ref{fig:scaling-main} varies the number of training examples and anchors. With only 16 training examples, the maps raise LoRA-target throughput by up to 12.3\% over the unadapted drafter, and 1,024 NuminaMath trajectories bring cross-model transfer to 97.0\% of native throughput on MATH.

\subsection{What does adaptation cost?}\label{sec:cost}
With the chosen recipes, a fit takes 4.6 minutes on average on two L40S GPUs for LoRA targets (0.15 GPU-hours) and 18.0 minutes for cross-model transfer (0.60 GPU-hours) excluding rollout generation and feature extraction (Appendix~\ref{app:costs}).

\subsection{Comparison with SD\texorpdfstring{$^2$}{2} and OmniDraft}\label{sec:sd2}
\begin{table}[t]\centering\caption{RelaySpec versus SD$^2$ and OmniDraft on LoRA-fine-tuned Qwen3-4B targets (single-request setting, fresh prompts). Values are speedups over the unadapted DFlash drafter, mean $\pm$ std. dev over three seeds. SD$^2$ trains steering and fine-tunes the drafter, and its frozen-drafter ablation trains only the steering. Each baseline is trained with its original objective and with the objective replaced by AUF. SD$^2$ with drafter fine-tuning and OmniDraft with AUF were trained together with RelaySpec in new runs, and the forward-KL and reverse-KL rows are those of the original comparison. Details: Appendix~\ref{app:sd2}.}
\label{tab:sd2-main}
\footnotesize
\setlength{\tabcolsep}{4pt}
\begin{tabular}{@{}llrrrrr@{}}\toprule
Method &Loss &Params (M) &GSM8K &KiCad &NanoCoder &HM\\\midrule
RelaySpec (five maps) & AUF & 32.8 & \textbf{1.400{\scriptsize$\pm$.014}} & \textbf{2.154{\scriptsize$\pm$.106}} & 1.093{\scriptsize$\pm$.017} & \textbf{1.433{\scriptsize$\pm$.023}} \\\midrule
SD$^2$ & forward KL & 626.6 & 1.293{\scriptsize$\pm$.018} & 1.927{\scriptsize$\pm$.029} & 1.041{\scriptsize$\pm$.029} & 1.332{\scriptsize$\pm$.011} \\
SD$^2$ & AUF & 626.6 & \underline{1.389{\scriptsize$\pm$.007}} & \underline{1.928{\scriptsize$\pm$.079}} & \textbf{1.117{\scriptsize$\pm$.020}} & \underline{1.406{\scriptsize$\pm$.012}} \\
SD$^2$, frozen drafter & forward KL & 44.6 & 1.218{\scriptsize$\pm$.018} & 1.758{\scriptsize$\pm$.047} & 0.991{\scriptsize$\pm$.027} & 1.250{\scriptsize$\pm$.026} \\
SD$^2$, frozen drafter & AUF & 44.6 & 1.292{\scriptsize$\pm$.014} & 1.481{\scriptsize$\pm$.007} & 1.050{\scriptsize$\pm$.006} & 1.249{\scriptsize$\pm$.008} \\
OmniDraft (drafter LoRA) & reverse KL & 9.2 & 1.314{\scriptsize$\pm$.035} & 1.393{\scriptsize$\pm$.015} & 1.031{\scriptsize$\pm$.020} & 1.225{\scriptsize$\pm$.020} \\
OmniDraft (drafter LoRA) & AUF & 9.2 & 1.376{\scriptsize$\pm$.023} & 1.752{\scriptsize$\pm$.077} & \underline{1.113{\scriptsize$\pm$.040}} & 1.366{\scriptsize$\pm$.031} \\\bottomrule
\end{tabular}
\end{table}

Besides their original objectives, we train SD$^2$ and OmniDraft with their objectives replaced by AUF. RelaySpec is on par with or slightly ahead of both (HM 1.433 against 1.406 for SD$^2$ and 1.366 for OmniDraft, Table~\ref{tab:sd2-main}), while training 19$\times$ fewer parameters than SD$^2$. It is ahead on KiCad, on par on GSM8K and slightly behind on NanoCoder.

\subsection{Maps versus a drafter LoRA}\label{sec:drafter-lora}
A drafter LoRA cannot read the features of a model of a different width. For Qwen3-8B $\leftarrow$ Qwen3-4B, training a drafter LoRA on top of frozen RelaySpec maps, a variant of RelaySpec, gives the highest throughput (0.983 of native, Table~\ref{tab:drafter-lora}). The maps (with reconstruction loss) alone reach 0.912. A drafter LoRA behind a projection trained jointly with AUF does well in domain but falls out of domain, to 0.466 on code and 0.679 on chat (HM 0.696), just as the maps trained with AUF do (Table~\ref{tab:drafter-lora-full}). On LoRA fine-tunes of Qwen3-4B, the maps and a drafter LoRA are on par (HM 1.547 and 1.549). Appendix~\ref{app:drafter-lora} gives the full comparison.
\begin{table}[!htbp]\centering
\caption{Qwen3-4B drafter reused for Qwen3-8B: throughput relative to the native drafter. Every row is fitted on the same 8,192 NuminaMath trajectories, so MATH and GSM8K are in domain and Code and Chat are out of domain. The drafter LoRA has rank 128 and is trained with AUF. In the last row the maps are fitted in closed form and frozen before the drafter LoRA is trained.}
\label{tab:drafter-lora}
\footnotesize
\begin{tabular}{@{}lrrrrrr@{}}\toprule
Method & Params (M) & MATH & GSM8K & Code & Chat & HM \\\midrule
Projection trained jointly with drafter LoRA & 89.1 & 0.919 & 0.967 & 0.466 & 0.679 & 0.696 \\
RelaySpec maps & 52.4 & 0.993 & 0.979 & 0.831 & 0.867 & 0.912 \\
RelaySpec maps + drafter LoRA & 89.1 & \textbf{1.039} & \textbf{1.101} & \textbf{0.872} & \textbf{0.950} & \textbf{0.983} \\\bottomrule
\end{tabular}
\end{table}

\needspace{4\baselineskip}
\subsection{Architecture and objective ablations}\label{sec:ablations}
\textbf{An equivalent parameterization.}
The maps and a direct update of the fusion are equivalent for targets of the same width (Section~\ref{sec:method-inputs}). When each is trained with its own learning rate, selected on held-out prompts, they give similar throughput (HM 1.440 and 1.443, Table~\ref{tab:tuned-direct}; learning rate sweep in Appendix~\ref{app:equivalence}).
\begin{table}[!htbp]\centering
\caption{Speedup over the unadapted drafter on the Qwen3-4B LoRA targets, each form with its own learning rate, tuned on a held-out set with a log-space sweep (mean of two fits over two different training subsets). Both forms have the same number of trained parameters.}
\label{tab:tuned-direct}
\footnotesize
\begin{tabular}{@{}lrrrr@{}}\toprule
Parameterization & GSM8K & KiCad & NanoCoder & HM\\\midrule
Maps $F_iW_i$ & 1.386 & 2.191 & 1.105 & 1.440\\
Direct update $F_i+D_i$ & 1.326 & 2.341 & 1.113 & 1.443\\\bottomrule
\end{tabular}
\end{table}

\textbf{A nonlinear map.}
Adding a nonlinear branch to each map, an MLP $W_ih+B_i\operatorname{SiLU}(A_ih)$~\citep{elfwing2018silu} with bottleneck width 256, gives no consistent benefit. It trails the linear maps on five of seven workloads and cannot be merged into the fusion projection (Appendix~\ref{app:nonlinear}).

\textbf{Which loss trains the maps.}
For LoRA targets, AUF has the highest HM (1.376 against 1.353 for decaying cross-entropy~\citep{chen2026dflash} and 1.052 for reconstruction), while for cross-model transfer reconstruction is far better (HM 0.912 against 0.710 of native throughput for AUF, with only the loss changed, Appendix~\ref{app:objective}).

\textbf{A closed-form fit.}\label{sec:domain} The feature term of Equation~\ref{eq:mse} is a least-squares problem per stream with solution $W_i=C_iA_i^{\dagger}$. It keeps 97.0--99.6\% of the iterative maps' in-domain throughput (Appendix~\ref{app:expansion-domain}).

\subsection{Generalization to a second drafter family}\label{sec:eagle}
With three input maps on a frozen EAGLE-3 drafter, throughput on the LoRA-fine-tuned Qwen3-4B targets rises 1.47--2.05$\times$ over the unadapted drafter (Table~\ref{tab:eagle-main}), and the Qwen3-4B EAGLE-3 drafter transferred to Qwen3-8B matches or beats the native one (103--108\% of its throughput, Table~\ref{tab:eagle}).

\subsection{Serving different models from one drafter}\label{sec:serving}
\begin{figure}[!htbp]
\centering
\includegraphics[width=\linewidth]{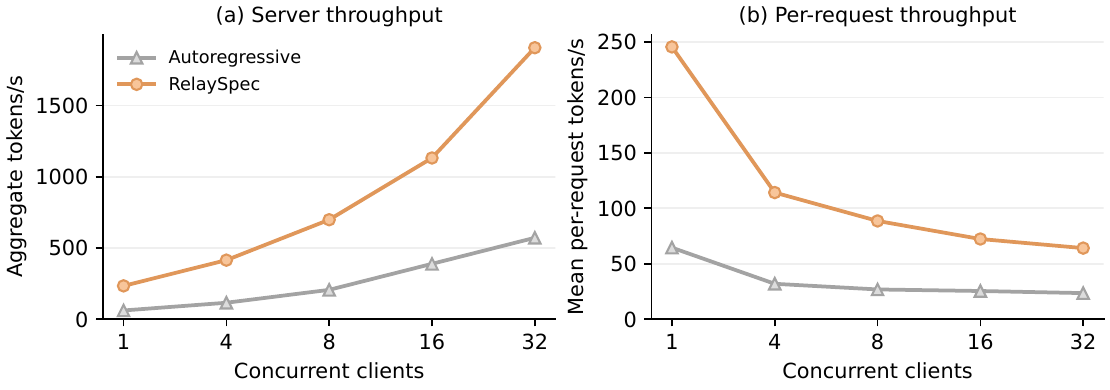}
\caption{vLLM serving of Qwen3-4B, Qwen3-4B + NanoCoder LoRA and Qwen3-8B from one frozen Qwen3-4B DFlash drafter. Details: Appendix~\ref{app:multimodel}.}
\label{fig:multimodel}
\end{figure}

In vLLM~\citep{kwon2023vllm}, one frozen Qwen3-4B DFlash drafter serves Qwen3-4B, its NanoCoder LoRA and Qwen3-8B together, with each request routed to its target and map. From 1 to 32 concurrent clients, aggregate throughput is 2.91--3.83$\times$ that of AR (Figure~\ref{fig:multimodel}). A drafter LoRA, SD$^2$ and OmniDraft cannot serve Qwen3-8B from this drafter, because its hidden width differs. When the same drafter serves three LoRA fine-tunes of Qwen3-4B, aggregate throughput at 32 clients is 1.77$\times$ that of the unadapted drafter (Appendix~\ref{app:audit-serving}).

\subsection{A second GPU architecture}\label{sec:spark}
On a DGX Spark (NVIDIA GB10, Blackwell), the same Qwen3-4B LoRA-target maps speed up the unadapted drafter by 1.40$\times$, 2.07$\times$ and 1.11$\times$ on GSM8K, KiCad and NanoCoder, matching the L40S results (1.41$\times$, 2.09$\times$ and 1.09$\times$, see Appendix~\ref{app:spark}).

\section{Analysis}\label{sec:analysis}
\textbf{Which loss to use.} A new model, such as Qwen3-8B in place of Qwen3-4B, mostly generates the same text as the original target, but its hidden states look different. Reconstruction targets this mismatch by mapping the new hidden states onto those the drafter was trained on (Appendix~\ref{app:theory}). A LoRA fine-tune instead was trained to generate different text, and mapping its hidden states back would make the drafter predict the original model's text. It therefore needs token supervision (AUF), as Section~\ref{sec:ablations} confirms.

\textbf{Why a few thousand examples are enough.} For a new model, learning the maps is essentially a linear regression problem, and solving it directly by least squares gives 97.0--99.6\% of the trained maps' throughput. Regression needs data in proportion to its number of inputs, not the model's size, and each example provides about 330 positions to learn from. On MATH, throughput stops improving at about 80--160 positions per input dimension (Figure~\ref{fig:scaling-main} and Appendix~\ref{app:theory}). On Code and Chat it keeps improving, so their gap is a result of fitting on math only, and in-domain fitting data largely closes that gap (Table~\ref{tab:same-domain}).

\textbf{The learned correction is low-rank.} For the GSM8K and NanoCoder LoRA targets, keeping only 256 of the 2,560 directions of each correction $W_i-I$ preserves 93--98\% of its gain in acceptance length. The maps thus learn a far simpler change than their size allows (Appendix~\ref{app:analysis-probes}).

\section{Limitations}\label{sec:limitations}
RelaySpec assumes that a trained drafter already exists for a related model. Our experiments cover targets of up to 8B parameters and LoRA fine-tuning only, not full fine-tuning, and transfer across model families remains the hardest case.

\section{Conclusion}\label{sec:conclusion}
RelaySpec shows that a feature-conditioned drafter need not be retrained when its target changes. For related models, a linear transformation of the target's features is enough: it is necessary to bridge a change in hidden width, and how close transfer comes to the native drafter is limited by how similar the two models are. Training only merged linear input maps speeds up LoRA targets by 1.40$\times$ on average, and a Qwen3-4B drafter transferred to Qwen3-8B reaches 99.4\% of native throughput on Spec-Bench. Because the drafter stays frozen, one drafter serves several targets at once, including models of different sizes. Each adaptation takes at most about 5 L40S GPU-hours, a small fraction of the compute needed to train a native drafter~\citep{chen2026dflash}.

\label{main-text-end}
\clearpage
\section*{AI use statement}
We used generative AI tools (LLM coding and writing assistants) to implement experiment and evaluation code, to process logs into tables and figures, and to edit the manuscript for readability. We did not use them to propose the method, formulate hypotheses or design the experiments. The authors reviewed all AI-assisted code and text, and take full responsibility for the content.

\section*{Ethics statement}
This work uses only publicly released models, adapters and datasets under their licenses and involves no human subjects or personal data. Speculative decoding accelerates inference while preserving the target model's output distribution, so RelaySpec inherits, and does not add to, the risks of the models it accelerates.

\section*{Reproducibility statement}
All model revisions, training recipes and evaluation protocols needed to reproduce our results are given in the appendix.
\bibliography{references}
\bibliographystyle{iclr2027_conference}
\FloatBarrier
\appendix
\raggedbottom
\renewcommand{\floatpagefraction}{0.85}\renewcommand{\topfraction}{0.9}\renewcommand{\bottomfraction}{0.8}\renewcommand{\textfraction}{0.07}
\setcounter{topnumber}{4}\setcounter{bottomnumber}{3}\setcounter{totalnumber}{6}
\section{Additional results}\label{app:additional}

\subsection{Comparison with SD$^2$ and OmniDraft}\label{app:sd2}
We port both methods to the Qwen3-4B DFlash drafter. SD$^2$~\citep{berdoz2026steering} adds a steering vector computed from the target features to every drafter MLP. Its main method also fine-tunes all 582.0M drafter parameters, while its ablation keeps the drafter frozen. OmniDraft~\citep{ramakrishnan2025omnidraft} trains a rank-32 LoRA on the drafter with a reverse-KL loss. All methods use the same 4,096 rollouts per task, 512 updates and three seeds, and are evaluated on 128 held-out prompts per task that appear nowhere else in our experiments. The held-out loss of SD$^2$ with drafter fine-tuning stops improving after about 160 updates, and more updates would not help it. We also retrain the baselines with their objectives replaced by AUF and refit RelaySpec in the same new runs as SD$^2$ with drafter fine-tuning and OmniDraft (HM 1.433, Table~\ref{tab:sd2-main}). RelaySpec's own HM was 1.406 in the original runs. Neither baseline handles a target of a different width, since SD$^2$ keeps the drafter's input layer and OmniDraft bridges vocabularies rather than hidden states. A new model would need the full 582M-parameter drafter retrained, against 52.4M parameters for our maps.

\subsection{Held-out prompt cohort}\label{app:fresh}
The evaluation prompts of Tables~\ref{tab:same-domain} and~\ref{tab:cross-domain} were also used during method development. To check that they do not favor RelaySpec, we evaluate the three math fits of Qwen3-8B $\leftarrow$ Qwen3-4B on 128 new MATH and 128 new Chat prompts that appear nowhere in our data. The fits reach 1.003--1.007 of native throughput on MATH and on average 0.920 of native throughput on Chat, in line with the original prompt sets (0.999 and 0.897).

\textbf{All three directions.} Five further cohorts of 128 unused prompts (MATH, GSM8K, LiveCodeBench, CodeAlpaca and Chat) test code and the other two pairs, with the recipe fixed in advance. Every result but one matches the original prompts within 0.02 or exceeds them (Table~\ref{tab:fresh-all}). The exception, Llama3.1-8B $\leftarrow$ Qwen3-4B on Chat, comes from the prompt source. The fresh chat prompts are from UltraFeedback's UltraChat subset, since its ShareGPT subset has none left, and the native Llama3.1-8B drafter was trained on UltraChat. The checkpoints of Qwen3-4B $\leftarrow$ Qwen3-8B were not kept, so we refit it with the same recipe. Its $\tau$ on the original prompts matches the paper's fit (4.92 against 4.92, and 5.49 against 5.50).

\textbf{Design choices.} Only Qwen3-8B $\leftarrow$ Qwen3-4B used the prompts of Tables~\ref{tab:same-domain} and~\ref{tab:cross-domain}, to choose the number of training examples (4,096, 8,192 or 16,384), the position coverage (25\%, 50\% or 100\%), the loss and the initialization (identity or Xavier). The map architecture was chosen on 128 separate NuminaMath problems, and the other pairs reuse the recipe unchanged.
\begin{table}[H]\centering
\caption{Throughput relative to the native drafter on fresh prompts and on the original prompts of Tables~\ref{tab:same-domain} and~\ref{tab:cross-domain}. For Qwen3-4B $\leftarrow$ Qwen3-8B, the original value is that of the refit. The fresh MATH value of Qwen3-8B $\leftarrow$ Qwen3-4B is the range over its three fits.}
\label{tab:fresh-all}
\footnotesize
\begin{tabular}{@{}llrr@{}}\toprule
Pair & Fit $\rightarrow$ evaluation set & Fresh & Original\\\midrule
Qwen3-8B $\leftarrow$ Qwen3-4B & NuminaMath $\rightarrow$ MATH & 1.003--1.007 & 0.999\\
 & CodeAlpaca $\rightarrow$ CodeAlpaca & 0.947 & 0.936\\
 & CodeAlpaca $\rightarrow$ LiveCodeBench & 0.956 & 0.964\\
 & Chat $\rightarrow$ Chat & 1.006 & 0.993\\\midrule
Qwen3-4B $\leftarrow$ Qwen3-8B & CodeAlpaca, refit $\rightarrow$ CodeAlpaca & 0.929 & 0.946\\
 & CodeAlpaca, refit $\rightarrow$ LiveCodeBench & 0.912 & 0.891\\\midrule

Llama3.1-8B $\leftarrow$ Qwen3-4B & NuminaMath $\rightarrow$ MATH & 0.964 & 0.946\\
 & NuminaMath $\rightarrow$ GSM8K & 0.700 & 0.710\\
 & CodeAlpaca $\rightarrow$ LiveCodeBench & 0.941 & 0.950\\
 & CodeAlpaca $\rightarrow$ CodeAlpaca & 0.793 & 0.761\\
 & Chat $\rightarrow$ Chat & 0.606 & 0.665\\\bottomrule
\end{tabular}
\end{table}

\subsection{Tokenizer-bridge cost}\label{app:e4}
Llama3.1-8B and Qwen3-4B use different tokenizers. At every draft block, the bridge~\citep{hf2024uag,timor2025heterogeneous} decodes the committed text and re-encodes it with the drafter's tokenizer, then converts the drafter's proposals into target tokens. Timing every tokenizer call shows that the bridge takes 2.0--4.1\% of request time; removing it would raise throughput by at most 1.04$\times$ (Table~\ref{tab:x-e4bridge}). The remaining gap to the native drafter therefore comes from lower acceptance length (Appendix~\ref{app:expansion-repeats}).
\begin{table}[!htbp]\centering
\caption{Tokenizer-bridge cost for Llama3.1-8B $\leftarrow$ Qwen3-4B over the three fits. $f$ is the bridge share of request time, and $1/(1-f)$ bounds the speedup from removing it.}\label{tab:x-e4bridge}
\footnotesize\begin{tabular}{@{}lrrrr@{}}\toprule
Workload & Mean output tokens & Tokenizer ms/token & Share of request time (\%) & Bound $1/(1-f)$\\\midrule
MATH & 652 & 0.258 & 3.26--3.45 & 1.036\\
GSM8K & 216 & 0.213 & 1.98--2.01 & 1.021\\
Code & 400 & 0.488 & 4.04--4.08 & 1.043\\
Chat & 507 & 0.544 & 3.15--3.21 & 1.033\\
\bottomrule\end{tabular}\end{table}

\subsection{Other hardware}\label{app:spark}
On a DGX Spark (NVIDIA GB10, Blackwell), the gain over the unadapted drafter matches the L40S (Table~\ref{tab:spark}). Speedups over AR are larger because single-request decoding is more bandwidth-bound on this device.
\begin{table}[!htbp]\centering
\caption{Qwen3-4B LoRA targets on a DGX Spark (NVIDIA GB10, Blackwell, 128\,GB unified memory) with the same checkpoints, prompts, 2,048-token cap and evaluator as Table~\ref{tab:main}. RelaySpec averages the three fits ($\pm$ std. dev).}
\label{tab:spark}
\footnotesize
\setlength{\tabcolsep}{4pt}
\begin{tabular}{@{}lrrrrrrr@{}}\toprule
&&\multicolumn{4}{c}{Speedup over AR}&\multicolumn{2}{c}{RelaySpec $\times$unadapted}\\\cmidrule(lr){3-6}\cmidrule(lr){7-8}
Workload&AR tok/s&Unadapted&RelaySpec&L40S RelaySpec&GB10&L40S\\\midrule
GSM8K & 20.10 & 3.96 & 5.55 & 4.65 & 1.399{\scriptsize$\pm$.008} & 1.41{\scriptsize$\pm$.04} \\
KiCad & 19.36 & 4.06 & 8.39 & 7.71 & 2.066{\scriptsize$\pm$.004} & 2.09{\scriptsize$\pm$.03} \\
NanoCoder & 20.13 & 4.68 & 5.21 & 4.30 & 1.113{\scriptsize$\pm$.002} & 1.09{\scriptsize$\pm$.03} \\
\bottomrule\end{tabular}\end{table}

\section{Models and evaluation protocol}\label{app:protocol}

\subsection{Models, datasets and timing}\label{app:models}
We call the cross-model pairs T1 (Qwen3-8B $\leftarrow$ Qwen3-4B), T2 (Qwen3-4B $\leftarrow$ Qwen3-8B), T3 (Llama3.2-3B $\leftarrow$ Llama3.1-8B) and T4 (Llama3.1-8B $\leftarrow$ Qwen3-4B). Each has five $d_r\times d_t$ maps with 52.4M parameters in total (62.9M for T3). The hidden widths are 2,560 for Qwen3-4B, 4,096 for Qwen3-8B and Llama3.1-8B, and 3,072 for Llama3.2-3B. Qwen3-4B and Qwen3-8B use feature layers $[1,9,17,25,33]$, Llama3.1-8B $[1,8,15,22,29]$ and Llama3.2-3B $[1,7,13,19,25]$. LoRA-target maps are square, with 32.8M parameters for Qwen3-4B and 83.9M for Qwen3-8B, and the task LoRA is merged into the target for single-request evaluation. We use Qwen3-4B at revision \texttt{1cfa9a7}, Qwen3-8B at \texttt{b968826}, their DFlash drafters at \texttt{b74e3a3} and \texttt{9b41424}, and the Unsloth Llama-3.1-8B- and Llama-3.2-3B-Instruct models~\citep{grattafiori2024llama3,meta2024llama32} at \texttt{4699cc7} and \texttt{006f5dc}.

\textbf{Datasets.} The LoRA-target workloads use GSM8K~\citep{cobbe2021gsm8k}, the KiCad netlist dataset~\citep{abijahkaj2026kicad} and CodeAlpaca~\citep{chaudhary2023codealpaca} (the \texttt{HuggingFaceH4/CodeAlpaca\_20K} release), which provides the NanoCoder and Qwen3-8B CodeAlpaca prompts. Cross-model maps are fit on NuminaMath~\citep{li2024numinamath}, CodeAlpaca or UltraFeedback~\citep{cui2024ultrafeedback} prompts and evaluated on MATH~\citep{hendrycks2021math}, GSM8K, CodeAlpaca, LiveCodeBench~\citep{jain2024livecodebench} and UltraFeedback chat prompts. Spec-Bench~\citep{xia2024survey} adds 480 prompts from six task types, and its mixed fit uses 16,384 trajectories, a third each from NuminaMath, CodeAlpaca and UltraFeedback chat, with the unchanged cross-model recipe.

\textbf{New LoRA targets.}\label{app:new-targets} We added two Qwen3-4B LoRA targets, chosen by a fixed rule: \texttt{paawandesai/qwen3-4b-nacha-writer}, which writes NACHA bank payment files (dataset \texttt{paawandesai/nacha-ach-writer}), and \texttt{KingLLM/medical-finetuned}, which answers patient questions as a doctor (the \texttt{chatdoctor\_healthcaremagic} subset of \texttt{Malikeh1375/medical-question-answering-datasets}). Over the unadapted drafter, RelaySpec raises $\tau$ from 5.85 to 14.53 on NACHA and from 4.80 to 6.59 on medical, a speedup of 2.42$\times$ and 1.36$\times$. Over AR (39.81 and 39.47 tokens/s, mean of three timing passes), the unadapted drafter, RelaySpec and a rank-128 drafter LoRA reach 4.37$\times$, 10.56$\times$ and 10.42$\times$ on NACHA, and 2.44$\times$, 3.32$\times$ and 3.32$\times$ on medical.

\textbf{Timing.}\label{app:timing} Single-request runs use PyTorch~\citep{paszke2019pytorch} 2.13, Transformers 5.16.1 and DFlash 0.1.0 with BF16 and SDPA, block size 16 (AR uses the block-size-1 path) and Qwen thinking disabled. The timer covers the whole generation call, including prefill, and closes with a CUDA synchronization. Setup and warmup are excluded. Throughput is the mean over requests of output tokens per second, and $\tau$ is the number of tokens emitted per verification step, including the target's correction or bonus token.

\subsection{Llama3.2-3B transfer without a native control}\label{app:llama-table}
Llama3.2-3B has no DFlash drafter, so Table~\ref{tab:llama-transfer} compares the transferred Llama3.1-8B drafter only with AR.
\begin{table}[!htbp]\centering
\caption{Llama3.2-3B $\leftarrow$ Llama3.1-8B (T3). Each row has 128 prompts.}
\label{tab:llama-transfer}\footnotesize
\begin{tabular}{lrrrr}\toprule
Workload & AR (tokens/s) & RelaySpec (tokens/s) & RelaySpec/AR & $\tau$\\\midrule
MATH&61.90&145.43&2.35$\times$&4.780\\
GSM8K&64.45&140.60&2.18$\times$&4.159\\
Code&63.09&118.57&1.88$\times$&3.440\\
Chat&64.72&104.43&1.61$\times$&2.974\\\bottomrule
\end{tabular}
\end{table}

\section{Repeated fits, sampled decoding, and in-domain fitting}\label{app:expansion}

\subsection{Training-subset repeats and sampling}\label{app:expansion-repeats}
\label{app:training}Each main configuration is fit on three training subsets of the same size, drawn with different selection seeds from the same pool after excluding held-out prompts. The subsets overlap but are never identical. Each target generates its own responses (capped at 4,096 tokens). Initialization, minibatch order and anchor or position sampling keep their original seeds, so the spread across fits measures sensitivity to the fitting data. Tables~\ref{tab:main}--\ref{tab:cross-domain} weight the three fits equally, and the std. dev in their captions is taken over the three per-fit ratios. The median pass-to-pass variation of throughput is 0.5\%. Across all cross-model pairs and workloads, including the tokenizer-bridged pair, the throughput ratio to the native drafter divided by the $\tau$ ratio lies between 0.97 and 1.05. Throughput differences therefore come from acceptance length. Some early greedy timings of T2 also included building the prompt tensor on the GPU, and using only the later timings changes its ratios by at most 0.006.

\textbf{Sampling.} Temperature-1 runs use top-$p$ 1 and top-$k$ 0, reset the sampling seed for each prompt, and use the upstream DFlash rejection sampler. For Llama3.1-8B $\leftarrow$ Qwen3-4B, the retokenized proposals form a deterministic target-vocabulary proposal that the target accepts with the point-mass rule~\citep{hf2024uag,timor2025heterogeneous}, which preserves the target's sampling distribution. AUF fits are not retrained for sampling, and the temperature-1 AR baseline is a separate run with the same prompts and seeds.

\subsection{In-domain fitting and the closed-form baseline}\label{app:expansion-domain}
In-domain fits use 16,384 CodeAlpaca or UltraFeedback ShareGPT training prompts, disjoint from the 128 evaluation prompts, with the cross-model recipe and three subsets per domain. Table~\ref{tab:same-domain}'s LiveCodeBench column evaluates the CodeAlpaca fits, and Table~\ref{tab:cross-domain}'s CodeAlpaca column the NuminaMath fits, to separate the fitting domain from the evaluation prompts.

The closed form solves the feature term of Eq.~\ref{eq:mse} exactly for each stream, giving $W_i=C_iA_i^{\dagger}$ with $A_i=\sum_{b,t}a_{bti}h_{i,bt}h_{i,bt}^{\top}$ and $C_i=\sum_{b,t}a_{bti}h^{(o)}_{i,bt}h_{i,bt}^{\top}$, where the weights $a_{bti}=1/(|S_b|(\|h^{(o)}_{i,bt}\|_2^2+10^{-6}))$ reproduce the normalization of Eq.~\ref{eq:norm-error} and the sums run over the same selected positions as the iterative fit. We accumulate $A_i$ and $C_i$ in FP64 and merge and export the maps exactly as for iterative fits. The closed form keeps 97.0--99.6\% of the iterative maps' throughput (Table~\ref{tab:x-domain}), and its fused-context error is in Table~\ref{tab:theory-residual}.
\begingroup\footnotesize\setlength{\tabcolsep}{2pt}\renewcommand{\arraystretch}{1.12}
\begin{longtable}{@{}>{\raggedright\arraybackslash}p{1.353cm}>{\raggedright\arraybackslash}p{1.933cm}>{\raggedright\arraybackslash}p{3.093cm}>{\raggedright\arraybackslash}p{3.480cm}>{\raggedright\arraybackslash}p{3.480cm}@{}}
\caption{Closed-form feature-only maps against the iterative in-domain fits of Table~\ref{tab:same-domain}, fitted on the same cohort.}\label{tab:x-domain}\\\toprule
Pair & Workload & Iterative $\times$native & Closed-form $\times$native & Closed form, \% of iterative\\\midrule\endfirsthead
\multicolumn{5}{l}{\textit{Continued}}\\\toprule Pair & Workload & Iterative $\times$native & Closed-form $\times$native & Closed form, \% of iterative\\\midrule\endhead\bottomrule\endfoot
T1 & CodeAlpaca & 0.936 & 0.933 & 99.6\\
T1 & Chat & 0.993 & 0.988 & 99.0\\
T2 & CodeAlpaca & 0.905 & 0.888 & 97.0\\
T2 & Chat & 0.903 & 0.897 & 98.6\\
T4 & CodeAlpaca & 0.761 & 0.748 & 98.3\\
T4 & Chat & 0.665 & 0.645 & 97.2\\
\end{longtable}\endgroup

Table~\ref{tab:fig2b} lists the speedups over AR that Figure~\ref{fig:headline}(b) plots.
\begin{table}[!htbp]\centering\caption{Speedups over AR behind Figure~\ref{fig:headline}(b), Qwen3-8B $\leftarrow$ Qwen3-4B with in-domain fitting data. The Code bars are LiveCodeBench with the CodeAlpaca fits. RelaySpec averages three fits ($\pm$ std. dev).}\label{tab:fig2b}
\footnotesize\begin{tabular}{@{}llrrr@{}}\toprule
Workload & Fitting data & AR (tokens/s) & Native drafter & RelaySpec\\\midrule
MATH & NuminaMath & 37.84 & 5.80$\times$ & 5.79$\times${\scriptsize$\pm$0.04}\\
GSM8K & NuminaMath & 37.76 & 4.71$\times$ & 4.64$\times${\scriptsize$\pm$0.04}\\
LiveCodeBench & CodeAlpaca & 37.50 & 4.04$\times$ & 3.89$\times${\scriptsize$\pm$0.01}\\
Chat & Chat & 35.09 & 2.56$\times$ & 2.54$\times${\scriptsize$\pm$0.02}\\
\bottomrule\end{tabular}\end{table}

\FloatBarrier
\subsection{One mixed fit per pair}\label{app:mixed-fits}
A mixed fit uses 16,384 trajectories, a third each from NuminaMath, CodeAlpaca and UltraFeedback chat, with the cross-model recipe (Appendix~\ref{app:models}). Table~\ref{tab:specbench} reports it for Qwen3-8B $\leftarrow$ Qwen3-4B. For the other two pairs it stays close to the in-domain fits of Table~\ref{tab:same-domain} (mean 0.912 against 0.923, and 0.801 against 0.806, Table~\ref{tab:mixed-vs-domain}), and for Llama3.1-8B $\leftarrow$ Qwen3-4B it removes most of the gap of the NuminaMath fit in Table~\ref{tab:cross-domain}. On all 480 Spec-Bench prompts, the three mixed fits reach 0.994, 0.946 and 0.705 of the native drafter, 2.49$\times$, 2.46$\times$ and 1.83$\times$ faster than AR, and every category gains (Table~\ref{tab:specbench-all}). There, the mixed fit is within a point of the best single-domain fit (0.994 against 0.946 for the math fit and 0.998 for the chat fit of Qwen3-8B $\leftarrow$ Qwen3-4B, and 0.705 against 0.621 and 0.712 for Llama3.1-8B $\leftarrow$ Qwen3-4B).
\begin{table}[H]\centering
\caption{One mixed fit per pair, throughput relative to the native drafter on the original prompts of Tables~\ref{tab:same-domain} and~\ref{tab:cross-domain}.}
\label{tab:mixed-vs-domain}
\footnotesize
\begin{tabular}{@{}lrrrrrr@{}}\toprule
Pair & MATH & GSM8K & LiveCodeBench & CodeAlpaca & Chat & Mean\\\midrule
Qwen3-4B $\leftarrow$ Qwen3-8B & 0.929 & 0.940 & 0.868 & 0.911 & 0.913 & 0.912\\
Llama3.1-8B $\leftarrow$ Qwen3-4B & 0.919 & 0.709 & 0.960 & 0.767 & 0.652 & 0.801\\\bottomrule
\end{tabular}
\end{table}
\begin{table}[H]\centering
\caption{One mixed fit per pair on all 480 Spec-Bench prompts, by category: speedup over AR and throughput relative to the native drafter.}
\label{tab:specbench-all}
\footnotesize
\setlength{\tabcolsep}{3.5pt}
\begin{tabular}{@{}llrrrrrrr@{}}\toprule
Pair & Metric & All & MT-Bench & \hd{Trans-\\lation} & \hd{Summar-\\ization} & QA & Math & RAG\\\midrule
Qwen3-8B $\leftarrow$ Qwen3-4B & $\times$AR & 2.49$\times$ & 2.85$\times$ & 1.91$\times$ & 1.76$\times$ & 1.87$\times$ & 4.38$\times$ & 2.19$\times$\\
 & $\times$native & 0.994 & 0.984 & 0.976 & 1.018 & 0.985 & 0.997 & 1.008\\\midrule
Qwen3-4B $\leftarrow$ Qwen3-8B & $\times$AR & 2.46$\times$ & 2.80$\times$ & 1.81$\times$ & 1.81$\times$ & 1.88$\times$ & 4.19$\times$ & 2.28$\times$\\
 & $\times$native & 0.946 & 0.960 & 0.967 & 0.931 & 0.947 & 0.938 & 0.936\\\midrule
Llama3.1-8B $\leftarrow$ Qwen3-4B & $\times$AR & 1.83$\times$ & 2.12$\times$ & 1.50$\times$ & 1.59$\times$ & 1.78$\times$ & 2.18$\times$ & 1.83$\times$\\
 & $\times$native & 0.705 & 0.746 & 0.740 & 0.648 & 0.722 & 0.706 & 0.671\\\bottomrule
\end{tabular}
\end{table}

\section{Nonlinear maps and EAGLE-3}\label{app:controls}

\subsection{Nonlinear maps}\label{app:nonlinear}
A nonlinear branch, $W_ih+B_i\operatorname{SiLU}(A_ih)$~\citep{elfwing2018silu} with bottleneck 256 and zero-initialized $B_i$, gives no consistent gain. It trails the linear maps on five of seven workloads (Table~\ref{tab:mlp-main}) and cannot be merged into the fusion projection.
\begin{table}[!htbp]\centering
\caption{Linear maps versus maps with a nonlinear branch, same data, loss and schedule (single fits with their own timing measurement, so throughput differs slightly from Table~\ref{tab:audit-scalinglora}, while $\tau$ matches). Throughput ratio is to the unadapted drafter for the LoRA targets and to the native drafter for Qwen3-8B $\leftarrow$ Qwen3-4B.}\label{tab:mlp-main}
\footnotesize\begin{tabular}{@{}llrrrr@{}}\toprule
&&\multicolumn{2}{c}{Throughput ratio}&\multicolumn{2}{c}{$\tau$}\\\cmidrule(lr){3-4}\cmidrule(lr){5-6}
Setting&Workload&Linear&MLP&Linear&MLP\\\midrule
LoRA targets & GSM8K & \textbf{1.395} & 1.381 & \textbf{5.99} & 5.95\\
 & KiCad & 1.855 & \textbf{1.910} & 11.26 & \textbf{11.41}\\
 & NanoCoder & \textbf{1.139} & 1.126 & \textbf{5.55} & 5.52\\\midrule
Qwen3-8B $\leftarrow$ Qwen3-4B & MATH & \textbf{1.002} & 0.982 & \textbf{7.98} & 7.98\\
 & GSM8K & \textbf{0.994} & 0.981 & 6.24 & \textbf{6.26}\\
 & Code & 0.842 & \textbf{0.847} & 4.74 & \textbf{4.78}\\
 & Chat & \textbf{0.904} & 0.902 & 2.89 & \textbf{2.90}\\
\bottomrule\end{tabular}\end{table}

\subsection{EAGLE-3 results}\label{app:eagle-results}
The EAGLE-3 drafters are AngelSlim's released checkpoints~\citep{cen2026angelslim}, \texttt{AngelSlim/Qwen3-4B\_eagle3} at revision \texttt{fd331e59} and \texttt{AngelSlim/Qwen3-8B\_eagle3} at \texttt{9629dfce}. For the LoRA targets, we train three identity-initialized $2560\times2560$ maps on EAGLE-3's feature layers $[2,18,33]$ with AUF over up to eight recurrent predictions (Table~\ref{tab:eagle-main}). For transfer to Qwen3-8B, three rectangular maps on the Qwen3-4B EAGLE-3 drafter are trained with the reconstruction recipe, and Table~\ref{tab:eagle} compares them with the native Qwen3-8B EAGLE-3 drafter.
\begin{table}[!htbp]\centering\caption{EAGLE-3 with three input maps, on 128 prompts per workload. The reference is the unadapted drafter, and RelaySpec throughput averages its timing passes.}
\label{tab:eagle-main}
\footnotesize
\setlength{\tabcolsep}{5pt}
\begin{tabular}{@{}llrrrrr@{}}\toprule
&&\multicolumn{2}{c}{Throughput (tokens/s)}& &\multicolumn{2}{c}{$\tau$}\\
\cmidrule(lr){3-4}\cmidrule(lr){6-7}
Setting &Workload &Reference &RelaySpec &Ratio $\times$ref &Reference &RelaySpec\\\midrule
LoRA Qwen3-4B &GSM8K&71.19&119.18&1.67&3.347&5.695\\
&KiCad&73.82&151.54&2.05&3.794&7.363\\
&NanoCoder&81.77&119.86&1.47&3.852&5.668\\\bottomrule

\end{tabular}
\end{table}

\begin{table}[!htbp]\centering
\caption{EAGLE-3 transfer from the Qwen3-4B drafter to Qwen3-8B (T1). The reference is the native Qwen3-8B EAGLE-3 drafter.}
\label{tab:eagle}
\footnotesize
\begin{tabular}{llrrr}\toprule
Setting&Workload&Reference (tokens/s)&RelaySpec (tokens/s)&Ratio\\\midrule
T1&MATH&72.18&77.99&1.08\\
T1&GSM8K&75.58&80.59&1.07\\
T1&Code&63.88&65.53&1.03\\
T1&Chat&61.82&63.41&1.03\\\bottomrule
\end{tabular}
\end{table}

\section{Concurrent serving}\label{app:serving}

\subsection{Serving models of different sizes}\label{app:multimodel}
One frozen Qwen3-4B DFlash drafter serves Qwen3-4B, Qwen3-4B + NanoCoder LoRA and Qwen3-8B together in vLLM, the last through the Qwen3-8B $\leftarrow$ Qwen3-4B maps. From 1 to 32 concurrent clients, RelaySpec is 2.91--3.83$\times$ faster than autoregressive decoding (Figure~\ref{fig:multimodel} and Table~\ref{tab:multimodel}). At one client, each target's speedup over vLLM's autoregressive decoding (4.65$\times$ for NanoCoder, 3.67$\times$ for Qwen3-8B and 3.21$\times$ for Qwen3-4B) matches its speedup when served alone in vLLM. These vLLM speedups are not comparable with the single-request speedups of Table~\ref{tab:main}, which use Transformers.
\begin{table}[H]\centering
\caption{Aggregate throughput (tokens/s) when one frozen Qwen3-4B DFlash drafter serves Qwen3-4B, Qwen3-4B + NanoCoder LoRA and Qwen3-8B together.}
\label{tab:multimodel}
\footnotesize
\begin{tabular}{@{}lrrrrr@{}}\toprule
Concurrent clients & 1 & 4 & 8 & 16 & 32\\\midrule
AR & 61.1 & 115.3 & 205.9 & 388.6 & 571.5\\
RelaySpec & 233.8 & 414.5 & 698.3 & 1{,}132.0 & 1{,}906.2\\
RelaySpec / AR & 3.83$\times$ & 3.59$\times$ & 3.39$\times$ & 2.91$\times$ & 3.34$\times$\\\bottomrule
\end{tabular}
\end{table}

\subsection{Serving LoRA fine-tunes}\label{app:audit-serving}
\begin{figure}[H]
\centering
\includegraphics[width=\linewidth]{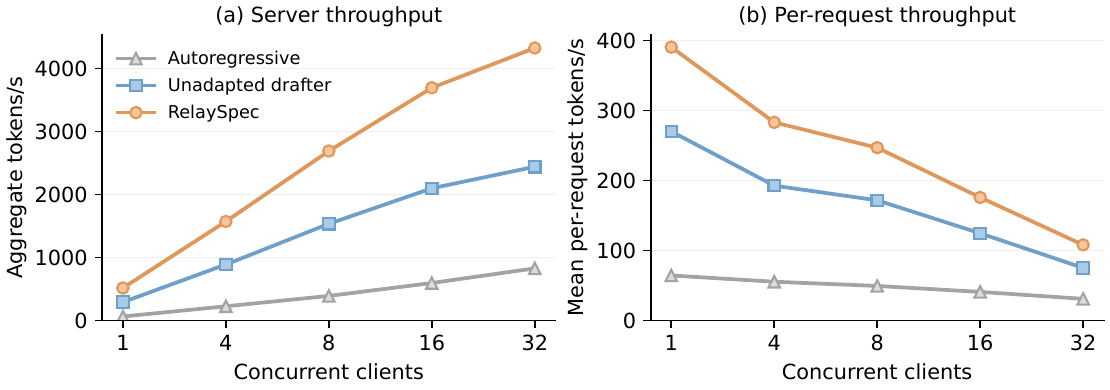}
\caption{vLLM serving of three LoRA-fine-tuned Qwen3-4B targets that share one frozen DFlash drafter (greedy, one L40S, 384 requests per point).}
\label{fig:serving}
\end{figure}

Figure~\ref{fig:serving} uses one vLLM 0.28.0 engine~\citep{kwon2023vllm} on one L40S with BF16, CUDA graphs and 15 DFlash proposals per block. It serves the Qwen3-4B target with its GSM8K, KiCad and NanoCoder LoRAs and a single frozen drafter, and each request selects its target LoRA and the matching set of five maps. Each point has 384 requests (128 per target) with response caps of 2,048 tokens (8,192 for KiCad). Aggregate throughput divides all returned tokens by the wall time until the last request finishes.
All LoRA variants share one frozen DFlash drafter, with each request routed to its map, and the gains persist under batched inference (Figure~\ref{fig:serving}). At 32 concurrent clients, aggregate throughput is 4,324 tokens/s, 1.77$\times$ that of the unadapted drafter and 5.2$\times$ that of AR.

\section{Adaptation cost and output length}\label{app:costs}
Table~\ref{tab:cost-main} gives the end-to-end cost of two adaptations on L40S GPUs, from generating the target's trajectories to fitting the maps, excluding the pretrained drafter's own training. Table~\ref{tab:fit-times} gives the map fitting time of every configuration in Tables~\ref{tab:main}--\ref{tab:cross-domain} on two L40S GPUs. On average, a fit takes 4.6 minutes for a LoRA target and 18.0 minutes for cross-model transfer.
\begin{table}[!htbp]\centering\caption{Adaptation cost of RelaySpec in L40S GPU-hours, measured end to end over target-generated trajectories, paired feature capture, and fitting on two GPUs.}
\label{tab:cost-main}
\footnotesize
\setlength{\tabcolsep}{2.7pt}
\begin{tabular}{@{}lrrrrrr@{}}\toprule
&\multicolumn{2}{c}{Data}&\multicolumn{4}{c}{GPU-hours}\\\cmidrule(lr){2-3}\cmidrule(lr){4-7}
Adaptation&Trajectories&Epochs&Generation&Features&Training&Total\\\midrule
RelaySpec, Qwen3-8B $\leftarrow$ Qwen3-4B & 16,384 & 3 & 3.36 & 1.13 & 0.55 & 5.04 \\
RelaySpec, Qwen3-4B + KiCad LoRA & 4,096 & 1 & 1.99 & 0.63 & 0.27 & 2.89 \\
\bottomrule

\end{tabular}
\end{table}

\begin{table}[!htbp]\centering
\caption{Map fitting time on two L40S GPUs for every configuration of Tables~\ref{tab:main}--\ref{tab:cross-domain}, averaged over the fits on the second and third training subsets of Appendix~\ref{app:expansion-repeats}. Times exclude rollout generation and feature extraction.}\label{tab:fit-times}
\footnotesize\setlength{\tabcolsep}{4pt}\begin{tabular}{@{}lrrrrrr@{}}\toprule
& \multicolumn{3}{c}{Qwen3-4B + LoRA} & \multicolumn{2}{c}{Qwen3-8B + LoRA} & \\\cmidrule(lr){2-4}\cmidrule(lr){5-6}
LoRA targets & GSM8K & KiCad & NanoCoder & GSM8K & CodeAlpaca & \emph{Avg.} \\\midrule
Updates & 512 & 512 & 512 & 512 & 512 &  \\
Minutes & 3.00 & 8.04 & 3.01 & 4.40 & 4.34 & 4.56 \\
GPU-hours & 0.100 & 0.268 & 0.100 & 0.147 & 0.145 & 0.152 \\
\bottomrule\end{tabular}

\vspace{6pt}
\begin{tabular}{@{}lrrrr@{}}\toprule
Cross-model transfer & \hd{Qwen3-8B $\leftarrow$\\Qwen3-4B} & \hd{Qwen3-4B $\leftarrow$\\Qwen3-8B} & \hd{Llama3.1-8B $\leftarrow$\\Qwen3-4B} & \emph{Avg.} \\\midrule
Updates & 6,144 & 6,144 & 6,144 &  \\
Minutes & 16.38 & 18.73 & 18.80 & 17.97 \\
GPU-hours & 0.546 & 0.624 & 0.627 & 0.599 \\
\bottomrule\end{tabular}\end{table}

\textbf{Output length and KiCad.}\label{app:lengths} KiCad responses are much longer than those of the other LoRA workloads (mean 5,040 against 153--218 tokens), but long outputs do not inflate its gain by amortizing fixed per-request costs. For the same fit, the gain over the unadapted drafter is 2.151$\times$ at the 2,048-token cap of Table~\ref{tab:main} and 1.895$\times$ at an 8,192-token cap, and under both caps it closely tracks the gain in acceptance length.

\section{Theoretical observations}\label{app:theory}
\textbf{Two sources of lost acceptance.} A mapped drafter can accept fewer proposals than the original drafter did with the original target for two reasons. Either its input context differs from the one the original target would supply (interface mismatch), or the new target prefers different continuations (distribution mismatch). Reconstruction reduces only the first, and the following bound makes this precise.

\textbf{Proposition 1.} If the drafter's proposal distribution is $L$-Lipschitz in total variation with respect to its contexts, then at every proposal position the acceptance probability under speculative sampling changes by at most $L\,\|c^{(o)}_t\|\sqrt{D(\widehat c_t,c^{(o)}_t)}$ when the drafter reads the mapped context $\widehat c_t$ instead of the original context $c^{(o)}_t$.

\emph{Proof.} Let $p$ be the new target's next-token distribution and $q_c$ the drafter's proposal distribution given contexts $c$. Speculative sampling accepts with probability $a(q)=\sum_x\min(p(x),q(x))=1-\operatorname{TV}(p,q)$~\citep{leviathan2023speculative,chen2023sampling}, so by the triangle inequality $|a(q_{\widehat c})-a(q_{c^{(o)}})|\le\operatorname{TV}(q_{\widehat c},q_{c^{(o)}})\le L\|\widehat c-c^{(o)}\|$, and $\|\widehat c_t-c^{(o)}_t\|=\|c^{(o)}_t\|\sqrt{D(\widehat c_t,c^{(o)}_t)}$ by Equation~\ref{eq:norm-error}, ignoring its $10^{-6}$ term. \hfill$\square$

Under greedy decoding the same distance controls acceptance whenever the induced logit change stays below the drafter's top-1 margin. The bound therefore identifies the quantity that reconstruction should minimize, the context term of Equation~\ref{eq:mse}. It does not involve distribution mismatch, which only token supervision can reduce.

\textbf{Interface residual and transfer quality.} Table~\ref{tab:theory-residual} lists the closed-form map's normalized context error on its own fitting features against the iterative same-dataset fit's throughput relative to native (Table~\ref{tab:same-domain}). Over these six settings the Pearson correlation is $-0.91$ (Spearman $-0.83$), and the cross-family pair has the largest residuals.
\begin{table}[!htbp]\centering
\caption{Closed-form context error and same-dataset throughput relative to native.}
\label{tab:theory-residual}
\footnotesize
\begin{tabular}{@{}llrr@{}}\toprule
Pair & Dataset & Context error & $\times$native\\\midrule
Qwen3-8B $\leftarrow$ Qwen3-4B & CodeAlpaca & 0.167 & 0.936\\
Qwen3-8B $\leftarrow$ Qwen3-4B & Chat & 0.197 & 0.993\\
Qwen3-4B $\leftarrow$ Qwen3-8B & CodeAlpaca & 0.192 & 0.905\\
Qwen3-4B $\leftarrow$ Qwen3-8B & Chat & 0.231 & 0.903\\
Llama3.1-8B $\leftarrow$ Qwen3-4B & CodeAlpaca & 0.257 & 0.761\\
Llama3.1-8B $\leftarrow$ Qwen3-4B & Chat & 0.302 & 0.665\\\bottomrule
\end{tabular}
\end{table}

\textbf{Choosing a source drafter.} A same-family drafter is a good default, since transfer within Qwen3 stays much closer to native than transfer to Llama3.1-8B (Table~\ref{tab:same-domain}). The stronger drafter architecture should also be preferred, since RelaySpec keeps a transferred drafter close to its native quality (Tables~\ref{tab:same-domain} and~\ref{tab:eagle}), and native DFlash is about three times faster than native EAGLE-3 for Qwen3-8B (219.8 against 72.2 tokens/s on MATH). Finally, the closed-form fit screens candidates without adapting each one. For a Llama3.2-3B target, its context error picks out the same-family drafter clearly, but does not order the two Qwen3 drafters, whose errors and throughputs are within 5\% of each other (Table~\ref{tab:source-choice}).
\begin{table}[H]\centering
\caption{Three candidate source drafters for a Llama3.2-3B target, fitted on NuminaMath with the same recipe. All three are fitted and evaluated together in one session, and throughput is the HM over MATH, GSM8K, Code and Chat.}
\label{tab:source-choice}
\footnotesize
\begin{tabular}{@{}lrrr@{}}\toprule
Source drafter & \hd{Context error of the\\closed-form maps} & \hd{Throughput\\$\times$AR (HM)} & $\tau$ (mean)\\\midrule
Llama3.1-8B DFlash (same family) & \textbf{0.193} & \textbf{2.258} & \textbf{3.833}\\
Qwen3-4B DFlash & 0.295 & 1.696 & 3.094\\
Qwen3-8B DFlash & 0.290 & 1.624 & 2.993\\\bottomrule
\end{tabular}
\end{table}

\textbf{Fitting the maps is a linear regression.} The feature term of Equation~\ref{eq:mse} asks each map $W_i$ to predict the original target's features $h^{(o)}_{i,t}$ from the new target's features $h_{i,t}$ at the selected positions. It is therefore an ordinary least-squares regression with $d_t$ inputs and $d_r$ outputs per stream, with the closed-form solution of Appendix~\ref{app:expansion-domain}. That solution performs nearly as well as the iterative fit (Table~\ref{tab:x-domain}), and a nonlinear map gives no consistent gain (Table~\ref{tab:mlp-main}). The change of interface between two models is therefore close to linear. For same-width targets the maps are equivalent to a direct update of the fusion projection (Appendix~\ref{app:equivalence}).

\textbf{Supervised positions per input dimension.} The estimation error of a least-squares fit falls with the number of training positions $n$ per input dimension, $n/d_t$, rather than with the size of the model. A NuminaMath trajectory of the Qwen3-8B $\leftarrow$ Qwen3-4B cohort averages 1,315 tokens, and supervising 25\% of positions gives 329.5 supervised positions per trajectory. The fits of Figure~\ref{fig:scaling-main}, with 16 to 16,384 trajectories, therefore span $n/d_t\approx$ 1.3 to 1,318 (Table~\ref{tab:scaling-complete}). On MATH, throughput flattens beyond $n/d_t\approx82$, while Code and Chat keep improving and stay below native (Table~\ref{tab:scaling-complete}). Their remaining gap comes from fitting on math only rather than from too little data, and in-domain fitting data closes most of it (Table~\ref{tab:same-domain}).
\begin{table}[!htbp]\centering
\caption{Cross-model supervision scaling for Qwen3-8B $\leftarrow$ Qwen3-4B (the right panel of Figure~\ref{fig:scaling-main}). Every fit supervises 25\% of positions and trains for three epochs. Here $n/d_t$ is the number of supervised positions per input dimension ($d_t=4{,}096$). Throughput is a percentage of the native Qwen3-8B drafter's.}
\label{tab:scaling-complete}
\footnotesize
\begin{tabular}{@{}rrrrrr@{}}\toprule
Trajectories & $n/d_t$ & MATH & GSM8K & Code & Chat\\\midrule
16 & 1.3 & 15.65 & 19.37 & 18.89 & 32.47\\
128 & 10 & 51.75 & 42.93 & 24.28 & 39.08\\
512 & 41 & 90.73 & 77.26 & 38.50 & 53.32\\
1,024 & 82 & 97.02 & 90.41 & 51.47 & 64.27\\
2,048 & 165 & 98.28 & 95.76 & 64.27 & 75.49\\
4,096 & 330 & 99.74 & 97.56 & 76.23 & 84.06\\
8,192 & 659 & 99.53 & 96.86 & 83.09 & 87.49\\
16,384 & 1,318 & 100.22 & 99.40 & 84.16 & 90.43\\
\bottomrule\end{tabular}\end{table}

\section{Analysis probes and initialization}
\label{app:analysis-probes}
\textbf{Low-rank corrections.} For the Qwen3-4B GSM8K and NanoCoder LoRA targets, we replace each learned correction $W_i-I$ by its best rank-$r$ approximation from the truncated singular-value decomposition, keep the identity, and evaluate the drafter again. Table~\ref{tab:rank-main} reports acceptance length, which under greedy decoding does not depend on timing. A few hundred of the 2,560 directions recover most of the gain. The useful correction therefore lies in a small subspace of the feature space.
\begin{table}[!htbp]\centering
\caption{Best rank-$r$ approximation of each learned correction $W_i-I$ (truncated singular-value decomposition, identity kept) for the Qwen3-4B LoRA targets. $\tau$ is the acceptance length on 128 prompts per task, and ``\% of gain'' is the share of the full correction's gain over the unadapted drafter that the truncated correction keeps. Each map has 2,560 directions.}\label{tab:rank-main}
\footnotesize\begin{tabular}{@{}lrrrr@{}}\toprule
&\multicolumn{2}{c}{GSM8K}&\multicolumn{2}{c}{NanoCoder}\\\cmidrule(lr){2-3}\cmidrule(lr){4-5}
Rank $r$ per map&$\tau$&\% of gain&$\tau$&\% of gain\\\midrule
Unadapted (0) & 4.472 & 0 & 5.111 & 0\\
1 & 4.913 & 29 & 5.239 & 29\\
2 & 5.072 & 40 & 5.259 & 34\\
64 & 5.931 & 96 & -- & --\\
128 & 5.928 & 96 & 5.492 & 86\\
256 & 5.964 & 98 & 5.521 & 93\\
Full (2,560) & 5.988 & 100 & 5.552 & 100\\
\bottomrule\end{tabular}\end{table}

\subsection{Rectangular-identity initialization}\label{app:identity-init}
We refit the Qwen3-8B $\leftarrow$ Qwen3-4B maps with each objective from a rectangular-identity initialization, which copies the first 2,560 of the 4,096 input coordinates, instead of Xavier initialization. Throughput changes by $-5\%$ to $+25\%$ (Table~\ref{tab:audit-crossprobe14}), and reconstruction keeps the highest $\tau$ on every workload under both initializations.
\begin{table}[!htbp]\centering\caption{Qwen3-8B $\leftarrow$ Qwen3-4B (T1) fits from Xavier and from rectangular-identity initialization, for reconstruction with 25\% of positions supervised, AUF and decaying cross-entropy.}\label{tab:audit-crossprobe14}
\footnotesize\setlength{\tabcolsep}{4pt}\begin{tabular}{@{}llrrlrrl@{}}\toprule
Workload & Objective & \hd{Xavier\\TPS} & \hd{Identity\\TPS} & \hd{TPS\\change} & \hd{Xavier\\$\tau$} & \hd{Identity\\$\tau$} & \hd{$\tau$\\change}\\\midrule
MATH & Reconstruction & 218.75 & 213.70 & $-$2.31\% & 7.973 & 7.983 & +0.14\%\\
MATH & AUF & 194.22 & 206.16 & +6.15\% & 6.892 & 7.326 & +6.29\%\\
MATH & Decaying CE & 194.69 & 203.74 & +4.65\% & 6.947 & 7.348 & +5.77\%\\
GSM8K & AUF & 162.05 & 175.35 & +8.21\% & 5.677 & 6.166 & +8.60\%\\
GSM8K & Decaying CE & 163.47 & 169.72 & +3.82\% & 5.693 & 6.073 & +6.68\%\\
GSM8K & Reconstruction & 172.35 & 166.70 & $-$3.28\% & 6.204 & 6.217 & +0.21\%\\
Code & Reconstruction & 125.98 & 119.49 & $-$5.15\% & 4.690 & 4.569 & $-$2.58\%\\
Code & Decaying CE & 61.56 & 76.02 & +23.49\% & 2.449 & 3.042 & +24.20\%\\
Code & AUF & 58.37 & 73.10 & +25.24\% & 2.346 & 2.931 & +24.94\%\\
Chat & Reconstruction & 78.31 & 76.13 & $-$2.78\% & 2.802 & 2.747 & $-$1.94\%\\
Chat & Decaying CE & 51.31 & 61.11 & +19.09\% & 1.812 & 2.183 & +20.52\%\\
Chat & AUF & 49.93 & 60.77 & +21.73\% & 1.767 & 2.163 & +22.41\%\\
\bottomrule\end{tabular}\end{table}

\section{Recipes and ablation results}\label{app:audit-main}

\subsection{Recipes}\label{app:audit-recipes}

\paragraph{LoRA targets.} The targets use the public LoRAs \texttt{witcheer/qwen3-4b-gsm8k-grpo}, \texttt{AbijahKaj/qwen3-4b-kicad-netlist} and \texttt{usernamebetter/nanocoder-v1} on Qwen3-4B, and \texttt{sumitdotml/lora-and-friends} and \texttt{lovepon/Qwen3-8B-code\_alpaca-lora} on Qwen3-8B. Each fit uses 4,096 rollouts that the LoRA target generates for training prompts disjoint from the 128 evaluation prompts. For each rollout we sample up to 32 response anchors. Each block, built as in SpecForge~\citep{li2026specforge}, holds the anchor and 15 masked positions, sees only the context before the anchor, and is trained with Eq.~\ref{eq:auf}, with gradients flowing through the frozen drafter into the maps. One epoch is 512 updates at global batch 8 with AdamW~\citep{loshchilov2019adamw} (learning rate $10^{-4}$, no weight decay, 5\% warmup, cosine decay, gradient clipping 1), and we evaluate the final checkpoint.

\paragraph{Cross-model transfer.} Fits use 16,384 new-target trajectories with responses capped at 4,096 tokens, three epochs at global batch 8 (6,144 updates), Xavier-initialized maps and learning rate $10^{-3}$. The 25\% of prompt and response positions supervised in each trajectory are fixed across epochs. For Llama3.1-8B $\leftarrow$ Qwen3-4B, paired features are taken at positions where the two tokenizations end on a shared text prefix, and proposals pass through the tokenizer bridge at inference.

\paragraph{Drafter LoRA.} Drafter-transformer LoRA uses rank 128 on the attention and MLP projections.

\subsection{Objective comparison}\label{app:audit-ablation}\label{app:objective}
In the cross-transfer panel of Table~\ref{tab:objectives-main}, MATH and GSM8K are in domain and Code and Chat are out of domain. The token losses received about twice the training compute of reconstruction, and reconstruction is still ahead in domain and far ahead out of domain.
\begin{table}[H]\centering
\caption{Objective comparison for the five maps, covering AUF, decaying cross-entropy (DFlash's training loss~\citep{chen2026dflash}, which weights proposal position $j$ by $\exp(-(j-1)/7)$ instead of stopping at the first error), and reconstruction, where MSE50 supervises half of the eligible positions. Values are throughput ratios to the unadapted drafter (LoRA) or native drafter (cross-transfer). LoRA-target values are single fits. Cross-transfer is Qwen3-8B $\leftarrow$ Qwen3-4B fitted on 8,192 NuminaMath trajectories. In the cross-transfer panel, rows share the data, initialization, schedule, learning rate and number of updates, so they differ only in the loss, and each loss is computed on its own positions. Best is bold and second best underlined.}

\label{tab:objectives-main}
\footnotesize
\setlength{\tabcolsep}{5pt}
\begin{tabular}{@{}lrrrr@{}}\toprule
LoRA-target objective &GSM8K &KiCad &NanoCoder &HM\\\midrule
Accept-until-fail &\textbf{1.376}&\underline{1.895}&\textbf{1.081}&\textbf{1.376}\\
Decaying cross-entropy &\underline{1.368}&\textbf{1.935}&\underline{1.031}&\underline{1.353}\\
Reconstruction, MSE50 &1.011&1.191&0.977&1.052\\\bottomrule
\end{tabular}\par\vspace{5pt}
\setlength{\tabcolsep}{3.5pt}
\begin{tabular}{@{}lrrrrrrr@{}}\toprule
Cross-transfer objective &\hd{Supervised\\per sequence} &MATH &GSM8K &Code &Chat &HM &\hd{Training\\time (min)}\\\midrule
Reconstruction & $\approx$330 (25\%) & \textbf{0.993} & \textbf{0.979} & \textbf{0.831} & \textbf{0.867} & \textbf{0.912} & 15\\
Decaying cross-entropy & 480 (32$\times$15) & 0.929 & \underline{0.971} & \underline{0.508} & \underline{0.692} & \underline{0.725} & 31\\
Accept-until-fail & $\le$480 (32$\times$15) & \underline{0.937} & 0.963 & 0.485 & 0.681 & 0.710 & 30\\\bottomrule
\end{tabular}

\end{table}

\FloatBarrier
\subsection{Cross-model supervision scaling}\label{app:scaling}
Table~\ref{tab:scaling-complete} (Appendix~\ref{app:theory}) gives the cross-model points of Figure~\ref{fig:scaling-main} (right). Table~\ref{tab:coverage-sweep} varies the fraction of supervised positions. Since no fraction is consistently better, we use 25\%.
\begin{table}[H]\centering
\caption{Position-coverage sweep for Qwen3-8B $\leftarrow$ Qwen3-4B, with throughput as a percentage of the native drafter.}
\label{tab:coverage-sweep}
\footnotesize
\begin{tabular}{@{}rrrrrr@{}}\toprule
Trajectories & Selected positions & MATH & GSM8K & Code & Chat\\\midrule
4,096 & 25\% & 99.74 & 97.56 & 76.23 & 84.06\\
4,096 & 50\% & 97.64 & 94.22 & 75.22 & 80.96\\
4,096 & 100\% & 99.71 & 97.97 & 77.85 & 85.37\\
8,192 & 25\% & 99.53 & 96.86 & 83.09 & 87.49\\
8,192 & 50\% & 99.86 & 97.53 & 83.22 & 88.82\\
8,192 & 100\% & 99.79 & 99.01 & 82.83 & 89.14\\
16,384 & 25\% & 100.22 & 99.40 & 84.16 & 90.43\\
16,384 & 50\% & 99.89 & 98.48 & 84.77 & 90.53\\
\bottomrule\end{tabular}\end{table}

\subsection{LoRA-target supervision scaling}\label{app:audit-scaling}

Tables~\ref{tab:audit-smalllora} and~\ref{tab:audit-scalinglora} give the LoRA-target points of Figure~\ref{fig:scaling-main} (left and middle), covering 16 to 2,048 training examples at 32 anchors and 4,096 to 16,384 examples or 8 to 128 anchors. Each point is an independent fit evaluated at its final checkpoint.

\begingroup\footnotesize\setlength{\tabcolsep}{4pt}
\begin{longtable}{@{}lrrrrrr@{}}
\caption{Small-data LoRA-target scaling of the five maps (AUF, one epoch, 32 anchors). Gain is over the unadapted drafter.}\label{tab:audit-smalllora}\\\toprule
Workload & Examples & \hd{Fit\\time (s)} & TPS & \hd{Gain over\\unadapted} & $\tau$ & \hd{Mean output\\tokens}\\\midrule\endfirsthead
\multicolumn{7}{l}{\textit{Continued}}\\\toprule Workload & Examples & \hd{Fit\\time (s)} & TPS & \hd{Gain over\\unadapted} & $\tau$ & \hd{Mean output\\tokens}\\\midrule\endhead\bottomrule\endfoot
GSM8K & 16 & 1.6 & 142.83 & +12.35\% & 4.91 & 152.76\\
GSM8K & 128 & 5.9 & 160.54 & +26.28\% & 5.36 & 152.76\\
GSM8K & 512 & 19.9 & 168.46 & +32.51\% & 5.66 & 152.76\\
GSM8K & 1,024 & 39.0 & 175.36 & +37.94\% & 5.72 & 152.76\\
GSM8K & 2,048 & 78.2 & 178.58 & +40.47\% & 5.87 & 152.76\\
KiCad & 16 & 2.3 & 176.91 & +8.31\% & 6.42 & 5040.14\\
KiCad & 128 & 11.3 & 207.30 & +26.91\% & 7.55 & 5040.14\\
KiCad & 512 & 37.7 & 236.12 & +44.56\% & 8.58 & 5040.14\\
KiCad & 1,024 & 85.2 & 262.02 & +60.42\% & 9.27 & 5040.14\\
KiCad & 2,048 & 163.7 & 290.60 & +77.91\% & 10.27 & 5040.14\\
Nano\-Coder & 16 & 1.8 & 151.60 & +0.93\% & 5.12 & 217.69\\
Nano\-Coder & 128 & 6.1 & 152.57 & +1.58\% & 5.17 & 217.69\\
Nano\-Coder & 512 & 20.4 & 159.15 & +5.95\% & 5.30 & 217.69\\
Nano\-Coder & 1,024 & 40.4 & 157.87 & +5.10\% & 5.37 & 217.69\\
Nano\-Coder & 2,048 & 80.2 & 162.89 & +8.44\% & 5.44 & 217.69\\
\end{longtable}\endgroup

\begingroup\footnotesize\setlength{\tabcolsep}{4pt}
\begin{longtable}{@{}lrrrrrr@{}}
\caption{Training-example and anchor sweeps of the five maps behind Figure~\ref{fig:scaling-main} (AUF). The 4,096-example, 32-anchor points are the first of the three fits averaged in Table~\ref{tab:main}.}\label{tab:audit-scalinglora}\\\toprule
Workload & Examples & Anchors & TPS & $\times$unadapted & $\tau$ & \hd{Fit\\time (s)}\\\midrule\endfirsthead
\multicolumn{7}{l}{\textit{Continued}}\\\toprule Workload & Examples & Anchors & TPS & $\times$unadapted & $\tau$ & \hd{Fit\\time (s)}\\\midrule\endhead\bottomrule\endfoot
GSM8K & 4096 & 8 & 171.43 & 1.3485 & 5.797 & 70.20\\
GSM8K & 4096 & 24 & 174.33 & 1.3713 & 5.924 & 121.09\\
GSM8K & 4096 & 32 & 174.90 & 1.3758 & 5.992 & 159.76\\
GSM8K & 4096 & 64 & 175.44 & 1.3800 & 6.044 & 293.66\\
GSM8K & 4096 & 128 & 182.39 & 1.4347 & 6.112 & 548.78\\
GSM8K & 8192 & 32 & 179.11 & 1.4088 & 6.065 & 309.52\\
GSM8K & 12288 & 32 & 186.85 & 1.4698 & 6.134 & 466.97\\
GSM8K & 16384 & 32 & 184.28 & 1.4495 & 6.198 & 618.88\\
KiCad & 4096 & 8 & 260.77 & 1.5965 & 10.006 & 178.18\\
KiCad & 4096 & 24 & 298.47 & 1.8273 & 11.137 & 260.22\\
KiCad & 4096 & 32 & 309.56 & 1.8952 & 11.259 & 319.25\\
KiCad & 4096 & 64 & 317.91 & 1.9463 & 11.717 & 448.98\\
KiCad & 4096 & 128 & 330.35 & 2.0224 & 11.930 & 788.16\\
KiCad & 8192 & 32 & 332.56 & 2.0360 & 12.096 & 662.57\\
KiCad & 12288 & 32 & 347.75 & 2.1290 & 12.419 & 1034.44\\
KiCad & 16384 & 32 & 347.85 & 2.1296 & 12.594 & 1426.56\\
Nano\-Coder & 4096 & 8 & 157.26 & 1.0470 & 5.331 & 69.94\\
Nano\-Coder & 4096 & 24 & 165.76 & 1.1036 & 5.517 & 125.28\\
Nano\-Coder & 4096 & 32 & 162.32 & 1.0807 & 5.549 & 165.37\\
Nano\-Coder & 4096 & 64 & 169.21 & 1.1265 & 5.587 & 298.66\\
Nano\-Coder & 4096 & 128 & 169.28 & 1.1270 & 5.625 & 586.43\\
Nano\-Coder & 8192 & 32 & 172.25 & 1.1467 & 5.605 & 327.32\\
Nano\-Coder & 12288 & 32 & 167.33 & 1.1140 & 5.607 & 490.16\\
Nano\-Coder & 16384 & 32 & 169.88 & 1.1310 & 5.672 & 656.52\\
\end{longtable}\endgroup

Table~\ref{tab:body-lora} gives the drafter-transformer LoRA points behind the dashed lines of Figure~\ref{fig:scaling-main} (middle).
\begin{table}[!htbp]\centering\caption{Drafter-transformer LoRA (rank 128) instead of maps, the dashed lines in the middle panel of Figure~\ref{fig:scaling-main}. Values are throughput ratios to the unadapted drafter for 4,096 rollouts and the given number of anchors per rollout (AUF).}\label{tab:body-lora}
\footnotesize\begin{tabular}{@{}lrrrrr@{}}\toprule
Anchors per rollout & 8 & 24 & 32 & 64 & 128\\\midrule
GSM8K & 1.379 & 1.402 & 1.364 & 1.401 & 1.406\\
KiCad & 1.593 & 1.738 & 1.755 & 1.865 & 1.915\\
NanoCoder & 1.091 & 1.113 & 1.098 & 1.123 & 1.104\\
\bottomrule\end{tabular}\end{table}

\subsection{The two terms of Equation~\ref{eq:mse}}\label{app:eq5-terms}
We train Qwen3-8B $\leftarrow$ Qwen3-4B with the cross-model recipe and change only Equation~\ref{eq:mse}, over three seeds (Table~\ref{tab:eq5-terms}). Both terms together give the highest $\tau$ and throughput, by several times the seed-to-seed standard deviation. The per-stream term alone trains with frequent loss spikes, likely because its error is divided by the original target's hidden-state norm, which can be small. It also acts as a regularizer. RMSNorm hides the scale of the fused vector, so without the per-stream term the map weights and the fused vector grow several times larger (Table~\ref{tab:eq5-stability}).
\begin{table}[H]\centering
\caption{Changing only Equation~\ref{eq:mse} for Qwen3-8B $\leftarrow$ Qwen3-4B: acceptance length $\tau$ and HM of throughput relative to the native drafter (greedy decoding), mean $\pm$ std. dev over three seeds. The fits are evaluated on separate held-out prompts, so their values differ from those of Tables~\ref{tab:same-domain} and~\ref{tab:cross-domain}.}
\label{tab:eq5-terms}
\footnotesize
\setlength{\tabcolsep}{3pt}
\begin{tabular}{@{}lrrrrrr@{}}\toprule
Trained on & MATH $\tau$ & GSM8K $\tau$ & Code $\tau$ & Chat $\tau$ & \hd{$\tau$\\(geo.\ mean)} & \hd{HM\\$\times$native}\\\midrule
Both terms & \textbf{7.491{\scriptsize$\pm$.010}} & 6.270{\scriptsize$\pm$.011} & \textbf{4.991{\scriptsize$\pm$.039}} & \textbf{2.691{\scriptsize$\pm$.013}} & \textbf{5.011{\scriptsize$\pm$.013}} & \textbf{0.935{\scriptsize$\pm$.002}}\\
Fused context only & 7.434{\scriptsize$\pm$.010} & 6.260{\scriptsize$\pm$.021} & 4.916{\scriptsize$\pm$.036} & 2.643{\scriptsize$\pm$.003} & 4.959{\scriptsize$\pm$.014} & 0.922{\scriptsize$\pm$.002}\\
Per-stream only & 7.425{\scriptsize$\pm$.005} & \textbf{6.293{\scriptsize$\pm$.011}} & 4.899{\scriptsize$\pm$.008} & 2.677{\scriptsize$\pm$.006} & 4.975{\scriptsize$\pm$.002} & 0.920{\scriptsize$\pm$.006}\\\bottomrule
\end{tabular}
\end{table}
\begin{table}[H]\centering
\caption{Stability and scale of the fits in Table~\ref{tab:eq5-terms}, mean over three seeds. A spike is an update whose loss exceeds twice the median of the previous 100 updates. Gradient-norm variability is measured over the second half of training. The map-weight ratio is the median over streams of $\|W_i\|_F$ divided by that of the least-squares maps, and the fused-vector ratio is the median over held-out tokens of the fused-vector norm before RMSNorm divided by the original target's.}
\label{tab:eq5-stability}
\footnotesize
\begin{tabular}{@{}lrrrr@{}}\toprule
Trained on & \hd{Loss spikes\\per run} & \hd{Gradient-norm\\variability} & \hd{Map weights\\ratio} & \hd{Fused-vector\\ratio}\\\midrule
Both terms & 2.7 & 0.70 & 0.86 & 0.97\\
Fused context only & 0.3 & 0.24 & 3.75 & 4.9\\
Per-stream only & 55.7 & 1.67 & 0.80 & 0.98\\\bottomrule
\end{tabular}
\end{table}

\section{Maps and a direct update of the fusion}\label{app:equivalence}

\textbf{Equivalence.} For a same-width target ($d_t=d_r$) and an invertible $F_i$, the maps and a direct update of the fusion give the same merged blocks with the same number of trained parameters:
\begin{equation*}
F_i+D_i=F_iW_i\quad\iff\quad W_i=I+F_i^{-1}D_i\quad\iff\quad D_i=F_i(W_i-I).
\end{equation*}
The identity start $W_i=I$ corresponds to $D_i=0$. A direct update needs $d_t=d_r$, while the maps also connect a target of a different width. Every fusion block of our DFlash and EAGLE-3 drafters has full rank (Table~\ref{tab:fusion-rank}), so the equivalence holds for all of them.
\begin{table}[H]\centering
\caption{Rank and conditioning of the fusion blocks $F_i$ of our DFlash and EAGLE-3 drafters, computed in double precision.}
\label{tab:fusion-rank}
\footnotesize
\setlength{\tabcolsep}{4pt}
\begin{tabular}{@{}lcccc@{}}\toprule
Drafter & Fusion blocks & Size of each block & Rank of each block & Condition number $\kappa(F_i)$\\\midrule
Qwen3-4B DFlash & 5 & 2,560 $\times$ 2,560 & 2,560 (full) & $3.6{\times}10^{4}$ to $1.2{\times}10^{6}$\\
Qwen3-8B DFlash & 5 & 4,096 $\times$ 4,096 & 4,096 (full) & $2.2{\times}10^{5}$ to $1.6{\times}10^{6}$\\
Llama3.1-8B DFlash & 5 & 4,096 $\times$ 4,096 & 4,096 (full) & $1.8{\times}10^{4}$ to $8.7{\times}10^{5}$\\
Qwen3-4B EAGLE-3 & 3 & 2,560 $\times$ 2,560 & 2,560 (full) & $3.2{\times}10^{4}$ to $1.3{\times}10^{5}$\\\bottomrule
\end{tabular}
\end{table}

\textbf{Learning rate.} Each form has its own best learning rate, $10^{-4}$ for the maps and $10^{-3}$ for the direct update, and at its best each reaches the same acceptance length (Table~\ref{tab:lr-sweep}). Table~\ref{tab:tuned-direct} gives the resulting throughput.
\begin{table}[H]\centering
\caption{Learning rate sweep on the Qwen3-4B DFlash drafter: acceptance length (mean over three targets) at each learning rate.}
\label{tab:lr-sweep}
\footnotesize
\begin{tabular}{@{}lrrrrr@{}}\toprule
Method & $3\times10^{-5}$ & $10^{-4}$ & $3\times10^{-4}$ & $10^{-3}$ & $3\times10^{-3}$\\\midrule
Maps & 6.64 & \textbf{7.06} & 6.99 & 6.44 & 6.14\\
Direct update & 5.78 & 6.14 & 6.62 & \textbf{7.09} & 7.04\\\bottomrule
\end{tabular}
\end{table}

\section{Maps versus a drafter LoRA}\label{app:drafter-lora}

\textbf{A model of a different width.} Table~\ref{tab:drafter-lora-full} gives the full comparison. Behind a frozen random projection, a drafter LoRA keeps only 0.344 of the native drafter's throughput. The maps reach 0.903 with the closed-form fit, 0.912 with gradient descent and 0.710 when trained with AUF. A drafter LoRA on top of frozen closed-form maps raises 0.903 to 0.983, about 9\% faster than the maps alone while costing 70\% more parameters, so most of the gain comes from the maps.
\begin{table}[H]\centering
\caption{Full comparison for Table~\ref{tab:drafter-lora}: Qwen3-4B drafter reused for Qwen3-8B, every row fitted on the same 8,192 NuminaMath trajectories (MATH and GSM8K in domain, Code and Chat out of domain), throughput relative to the native drafter. The maps use the reconstruction loss unless marked AUF; the drafter LoRA has rank 128 and is trained with AUF.}
\label{tab:drafter-lora-full}
\footnotesize
\begin{tabular}{@{}lrrrrrr@{}}\toprule
In front of the frozen fusion & Params (M) & MATH & GSM8K & Code & Chat & HM \\\midrule
\multicolumn{7}{@{}l}{\emph{Drafter LoRA without RelaySpec maps}}\\
Frozen random projection + drafter LoRA & 36.7 & 0.411 & 0.431 & 0.232 & 0.391 & 0.344 \\
Projection trained jointly with drafter LoRA (AUF) & 89.1 & 0.919 & 0.967 & 0.466 & 0.679 & 0.696 \\\midrule
\multicolumn{7}{@{}l}{\emph{RelaySpec maps only}}\\
Maps trained with AUF & 52.4 & 0.937 & 0.963 & 0.485 & 0.681 & 0.710 \\
Closed-form maps & 52.4 & 0.965 & 0.946 & 0.824 & 0.892 & 0.903 \\
Gradient-descent maps & 52.4 & 0.993 & 0.979 & 0.831 & 0.867 & 0.912 \\\midrule
\multicolumn{7}{@{}l}{\emph{RelaySpec maps + drafter LoRA}}\\
Closed-form maps + drafter LoRA & 89.1 & 1.039 & 1.101 & 0.872 & 0.950 & \textbf{0.983} \\
Gradient-descent maps + drafter LoRA & 89.1 & 1.037 & 1.097 & 0.871 & 0.920 & 0.973 \\\bottomrule
\end{tabular}
\end{table}

\textbf{LoRA fine-tunes of the same model.} The maps and a drafter LoRA are on par (Table~\ref{tab:drafter-lora-same}), and for a single fine-tune both can be merged.
\begin{table}[H]\centering
\caption{Speedup over the unadapted drafter on LoRA fine-tunes of Qwen3-4B, each method with its own learning rate. NACHA and Medical are described in Appendix~\ref{app:new-targets}.}
\label{tab:drafter-lora-same}
\footnotesize
\begin{tabular}{@{}lrrrrrr@{}}\toprule
Method & GSM8K & KiCad & NanoCoder & NACHA & Medical & HM \\\midrule
Drafter LoRA (rank 128, 36.7M params) & 1.369 & 2.326 & 1.097 & 2.383 & 1.359 & 1.549 \\
RelaySpec maps (32.8M params) & 1.386 & 2.191 & 1.105 & 2.416 & 1.360 & 1.547 \\\bottomrule
\end{tabular}
\end{table}

\end{document}